\documentclass[11pt]{article}
\usepackage[preprint]{acl}
\usepackage{times}
\usepackage{latexsym}
\usepackage[T1]{fontenc}
\usepackage[utf8]{inputenc}
\usepackage{microtype}
\usepackage{inconsolata}
\usepackage{amsmath,amssymb}
\usepackage{graphicx,booktabs,multirow,array}
\newif\ifpreprint\preprinttrue
\renewcommand{\footnotesize}{\fontsize{8}{9.5}\selectfont}
\title{Same Weights, Different Tokens:\\ How Silent Library Changes Distort Multilingual Evaluation}
\author{Ahsanul Karim Raiyan \quad Raiyan Ahmed \quad Sayed Ashraful Islam Opin \\
  \bfseries Mohammed Rayyanul Haque \quad Oishee Debnath \quad Ibne Farabi Shihab}
\hypersetup{pdftitle={Same Weights, Different Tokens: How Silent Library Changes Distort Multilingual Evaluation},
  pdfauthor={Ahsanul Karim Raiyan, Raiyan Ahmed, Sayed Ashraful Islam Opin, Mohammed Rayyanul Haque, Oishee Debnath, Ibne Farabi Shihab}}
\begin{document}
\maketitle
\begin{abstract}
A multilingual benchmark score is read as a property of a model, but it also depends on the library that turns text into token ids.
Hugging Face Transformers releases from 5.6.0 up to, but not including, 5.18.0 cut vowel signs and other combining marks from their letters when they load official Qwen3.5 and Qwen3.8 models; no error is raised and English ids do not change. Turning off one code branch in 5.6.0 restores the right ids on every passage we tested.
We measure the cost by holding weights, text, prompt and scoring code fixed and changing only the ids.
On Belebele, Qwen3.5-4B loses 18.1 points on average over 12 affected languages and 32.9 points in Tamil, and falls from first to third of seven models.
On XCOPA, the extra Tamil loss of Qwen3.8-27B relative to Gemma 4 31B shrinks from 33.8 points with the faulty ids to 2.2 with the right ones.
Most of the harm is general fragmentation: in four languages, the same number of random cuts costs 14.1 of the 18.2 points.
Two further families, Granite 4.1 and OLMo 3, show a milder loss in earlier releases while their English scores hold; in others the ids change without harm, or English breaks too.
The library has since been repaired for the models we score, but a repair does not correct scores already published, so we recommend that evaluations report the library version and a hash of the token ids.
\end{abstract}

\section{Introduction}\label{sec:intro}

\begin{figure*}[t]
\centering
\includegraphics[width=\textwidth]{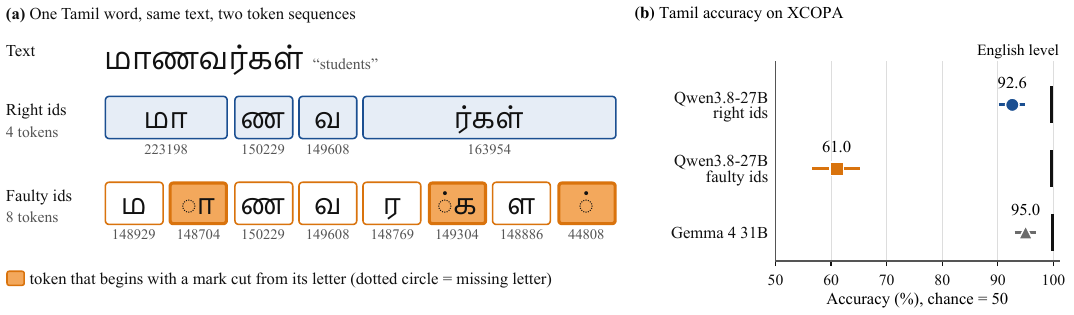}
\caption{\textbf{Same weights, same text, different tokens.} (a) A Tamil word under the right ids, which keep each vowel sign with its letter, and under the faulty ids, which cut the signs off. (b) Accuracy (\%) on the 500 Tamil questions of XCOPA. Markers show accuracy, horizontal bars 95\% intervals, and vertical ticks the accuracy of the same model in English. The ids of Gemma 4 31B are the same in the faulty release and in today's. In our runs the library release alone decides whether Qwen looks close to Gemma or far behind it.}
\label{fig:teaser}
\end{figure*}

A library upgrade can change a model's score without changing a single weight. Qwen3.8-27B answers 92.6\% of the Tamil questions in XCOPA~\cite{xcopa} correctly when the text is split as in training, and 61.0\% when the same text passes through a later release of Hugging Face Transformers~\cite{transformers} (Fig.~\ref{fig:teaser}). A reader who sees only the second number will blame the model.

\textbf{The fault.} Qwen3.5~\cite{qwen35} and Qwen3.8~\cite{qwen38} were trained with a splitting rule that keeps combining marks, such as the vowel signs of Tamil, with their letters. Releases from 5.6.0 up to, but not including, 5.18.0 load these models with a rule that matches letters only. Vowel signs are then cut from their letters, and the model reads token sequences unlike those it was trained on.

\textbf{Why nobody sees it.} The library raises no error and no warning. English ids do not change, so an English test passes. The model still answers, only worse, so a low score in Tamil looks like a weakness of the model.

\textbf{The idea.} We hold the weights, text, prompt and scoring code fixed and vary only the token ids, taking them from one release or another. Any difference in score then has one possible cause, the release. We call the ids of the release that the model was made with the \emph{right ids}, and those of a release in the window above the \emph{faulty ids}.

\textbf{What it costs.} Over 12 affected languages of Belebele~\cite{belebele}, Qwen3.5-4B loses 18.1 points on average $[16.5, 19.7]$, from 6.6 in Hindi to 32.9 in Tamil. Most of this harm is general fragmentation and not the loss of the marks: in four languages, cutting the text at the same number of random places costs 14.1 points, against 18.2 for the fault.

\textbf{What it distorts.} The loss is large enough to change conclusions. Qwen3.5-4B has the highest mean of seven models with the right ids and the third highest with the faulty ids. We also revisit the untuned base models of a recent study~\cite{du2026lost}, which reports a larger Tamil loss for Qwen than for Gemma~4~\cite{gemma4} and states that these models ran on release 5.17.0. In our runs on XCOPA, the extra Tamil loss of Qwen3.8-27B is 33.8 points with the faulty ids and 2.2 $[-0.2, 4.8]$ with the right ids. On Belebele 8.1 points remain, so the release does not explain everything. We did not score the tuned models of that study or reproduce the size of its reported loss.

\textbf{How far it reaches.} The scored models load correctly again since 5.18.0, and we do not claim that such harm is common. We searched today's release for damage that English does not show outside the Qwen3.5 family, and found none in the 8 parent models that our frozen rule left to test. A small second search found one case, a Persian model. In earlier 5.x releases two more families, Granite~4.1 and OLMo~3~\cite{olmo3}, lose 2.8 and 2.4 points on average over the same 12 languages while their English scores hold.

Our contributions are:
\begin{itemize}
\item \textbf{A traced fault.} One branch in release 5.6.0 causes the wrong ids; turning it off restores them (Section~\ref{sec:fault}).
\item \textbf{A measured cost with a control.} Random cuts separate fragmentation from the loss of the marks (Sections~\ref{sec:cost} and~\ref{sec:cause}).
\item \textbf{Two changed conclusions.} The release reorders seven models and creates most of a contrast between two families (Sections~\ref{sec:rank} and~\ref{sec:published}).
\item \textbf{A tested boundary.} We report which other families lose points, which do not, and three failed tests of ours (Section~\ref{sec:reach}), then recommend what to report (Section~\ref{sec:discussion}).
\end{itemize}

\section{Related Work}\label{sec:related}

\textbf{Tokenization and unequal cost across languages.}
Subword tokenizers~\cite{bpe,sentencepiece} spend more tokens on the same content in some languages than in others~\cite{petrov2023}, which raises price and lowers utility~\cite{ahia2023}, and the choice of tokenizer affects accuracy in a given language~\cite{rust2021}. One source is a splitting rule that accepts letters only and so cuts words at every vowel sign. This rule limits how compactly a tokenizer can encode many scripts~\cite{vowel2026}, Nepali~\cite{nepali2026} and Tamil~\cite{tamiltok2026} among them. These studies treat the rule as a design choice, fixed when the tokenizer is trained. We study models trained with the correct rule and later loaded with the wrong one, and we measure task accuracy.

\textbf{Tokenizer faults and non-canonical tokenization.}
A model can lose accuracy when the same text is split in a way it did not see in training. This loss varies across languages and is larger where text is already more fragmented~\cite{noncanon2026}. In Bangla and in English, cutting the same text into more tokens lowers reading comprehension~\cite{bangla2026}. In both studies the authors impose the cuts. Faults also arise in practice: an outdated tokenizer setting, read by a recent library release, made unlearning look more complete than it was~\cite{tinyaya2026}; users have reported normalization rules lost between major releases~\cite{hfissue50674}; and the Nepali study warns in one paragraph that recent releases rebuild the splitting rule at load time~\cite{nepali2026}. We measure what that rebuild costs per language, and we compare it with the same number of cuts at random places.

\textbf{Reproducibility and versions in evaluation.}
BLEU changes with the tokenization applied before scoring~\cite{post2018}, one of many omitted details behind calls for fuller reporting~\cite{dodge2019,pineau2021} and shared evaluation code~\cite{biderman2024}. With weights fixed, the inference engine alone can move benchmark scores~\cite{backends2026,sideeffect2026}. Those studies compare engines; we keep the scoring code fixed and change only the token ids that two releases of one library produce. We then test one published comparison~\cite{du2026lost}, whose authors state their library versions.

\section{The Fault}\label{sec:fault}

\textbf{What changed.} For a range of releases, Transformers~\cite{transformers} loads the official Qwen3.5 and Qwen3.8 models with the wrong splitting rule. A tokenizer first splits text into word-like blocks and then encodes each block separately. These models were trained with a rule that keeps combining marks attached to letters, \verb|[\p{L}\p{M}]+|. The affected releases use \verb|\p{L}+| instead, which cuts vowel signs and other marks from their letters. The model then receives more and shorter tokens. All of them are valid entries of its vocabulary, so it runs and returns plausible scores.

\textbf{Which releases.} The fault starts in release 5.6.0 (22 April 2026) and ends with the repair in 5.18.0 (30 September 2026). We tested 11 releases inside this window, and all 11 are wrong. The window holds for the models we score, not for every Qwen model type: Qwen3.8-2.4T-A95B is already wrong in 5.3.0 and 5.4.0.

\textbf{Which languages.} The fault is invisible in English. Of the 122 languages in Belebele~\cite{belebele}, 92, English included, receive identical ids. We call the increase in token count, relative to the right ids, the \emph{exposure} of a language. It is 77.3\% for Thai, 51.6\% for Tamil and 49.3\% for Hindi, but only 1.2\% for Arabic.

\textbf{One branch causes the fault.} The checkpoints declare the class \texttt{Qwen2Tokenizer}, although their own \texttt{tokenizer.json} holds the correct rule. Up to 5.5.4 the library met this mismatch by loading the file. Release 5.6.0 added a branch that uses the declared class, and that class rebuilds the splitter with the letters-only rule of Qwen2. To test this cause, we compare the ids with those of the model's own file on 488 distinct Belebele passages per language, in English, Tamil, Thai and Hindi. Release 5.5.4 matches the file on 488 of 488 in all four languages. Release 5.6.0 matches on 488 of 488 in English and on 0 of 488 in the other three. With only that branch turned off, 5.6.0 matches on 488 of 488 in all four. The counts are the same for Qwen3.5-0.8B, 2B and 4B and for Qwen3.8-27B (Appendix~\ref{sec:s-census}).

\textbf{The repair covers the scored models.} Release 5.18.0 lists the Qwen3.5 model types whose declared class is wrong~\cite{hfpr49116}. The list omits the text-only type, and a later pull request reports that such checkpoints still load the letters-only rule~\cite{hfpr51125}. We did not test that report.

\section{Method}\label{sec:method}

We change one variable, the token ids, and score both versions of each question with the same weights\ifpreprint{} (Fig.~\ref{fig:design})\fi.

\ifpreprint
\begin{figure*}[t]
\centering
\includegraphics[width=\textwidth]{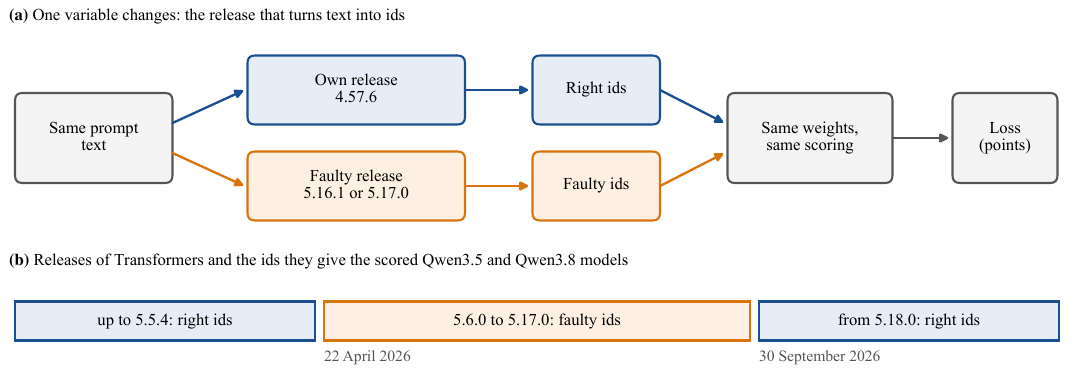}
\caption{\textbf{Only the release differs between the two arms.} (a) The same prompt text is turned into ids by the model's own release and by a faulty one, and one model environment scores both, so a difference in accuracy comes from the ids. (b) The window of faulty releases for the models we score, with the dates of the release that brought the fault and of the repair.}
\label{fig:design}
\end{figure*}
\fi

\textbf{Isolating the release.} The ids come from the real releases, not from a simulation of the fault. Each release runs in its own environment and writes its ids to disk. One separate model environment then reads both sets, so weights, text, prompt, model code and scoring code are shared. The \emph{right ids} come from the release the model was made with, its \emph{own release}: 4.57.6 for Qwen3.5 and Qwen3.8. The \emph{faulty ids} come from 5.16.1 for the Qwen3.5 experiments and from 5.17.0, the release used in the published comparison~\cite{du2026lost}, for Qwen3.8. Where both releases give the same ids, as in English, the loss is zero by construction.

\textbf{Tasks and scoring.} The main task is Belebele, four-option reading comprehension over parallel passages. The prompt holds the passage, the question and the options, without examples and with thinking turned off. The prediction is the option letter with the highest next-token score, so no answer has to be parsed from generated text. We study the 12 languages with exposure of at least 15\%. Of the 900 questions, 200 serve only to check that a language is usable, meaning that Qwen3.5-4B reaches at least 45\% with right ids; all 12 languages qualify. The other 700 questions give every reported 12-language result, and no passage appears in both parts. For the published comparison we add XCOPA~\cite{xcopa} and SIB-200~\cite{sib200}, and use all 900 Belebele questions because no language is selected there.

\textbf{Cost.} Let $A_{r}(m,\ell)$ be the accuracy of model $m$ in language $\ell$ when its ids come from release $r$. The loss is
\begin{equation}
L(m,\ell) = A_{\mathrm{right}}(m,\ell) - A_{\mathrm{faulty}}(m,\ell),
\label{eq:loss}
\end{equation}
in percentage points, or \emph{points}. A positive loss means that the fault hurts. Means over languages weight each language equally.

\textbf{Extra Tamil loss.} How much more does one family lose from English to Tamil than another? Each family's drop from English removes its overall strength, and subtracting the two drops removes the difficulty that Tamil poses to both. For Qwen (Q) and Gemma (G), the \emph{extra Tamil loss} of Qwen with ids from release $r$ is
\begin{equation}
\begin{split}
E_{r} = {} & \bigl[A_{r}(\mathrm{Q},\mathrm{en}) - A_{r}(\mathrm{Q},\mathrm{ta})\bigr] \\
 & {} - \bigl[A_{r}(\mathrm{G},\mathrm{en}) - A_{r}(\mathrm{G},\mathrm{ta})\bigr].
\end{split}
\label{eq:extra}
\end{equation}
The fault leaves the ids of Gemma unchanged, so only the Qwen Tamil term can move. We report the shrinkage, $1 - E_{\mathrm{right}}/E_{\mathrm{faulty}}$: the share of the extra loss that disappears when Qwen receives its right ids.

\textbf{Intervals.} All intervals are 95\% and come from a paired bootstrap, with 10,000 draws in every Qwen experiment. Several Belebele questions can share a passage, so we resample passages, not questions, and use the same draw for both id sets and for all languages. XCOPA and SIB-200 are resampled by item. A ranking involves many comparisons at once. There we use simultaneous max-$t$ intervals, which are widened so that all of them hold together with 95\% confidence. We call a difference \emph{resolved} when its interval excludes zero, and a ranking \emph{reversed} only when both id sets give resolved differences of opposite sign.

\textbf{Rules fixed in advance.} We froze the tasks, languages, main model and decision rules of each experiment before seeing the scores they govern, and we report the tests that failed (Section~\ref{sec:reach}). Two departures matter here. The ranking test on the 12-language mean is post hoc: we added it after seeing the data. The primary task of the published comparison was changed from SIB-200 to XCOPA after the first freeze but before any score, because the published results show no language loss on SIB-200.

\textbf{Implementation details.} The main model is Qwen3.5-4B; the 2B and 0.8B models are secondary. Qwen3.8-27B and gemma-4-31B-it~\cite{gemma4} run in bf16. XCOPA and SIB-200 use the system and user frame of the original authors; their question wording for these tasks is not public, so that wording is ours. Belebele keeps our own prompt. Prompts, seeds and model revisions are in the appendix.

\section{What the Fault Costs}\label{sec:cost}

\begin{figure}[t]
\centering
\includegraphics[width=\columnwidth]{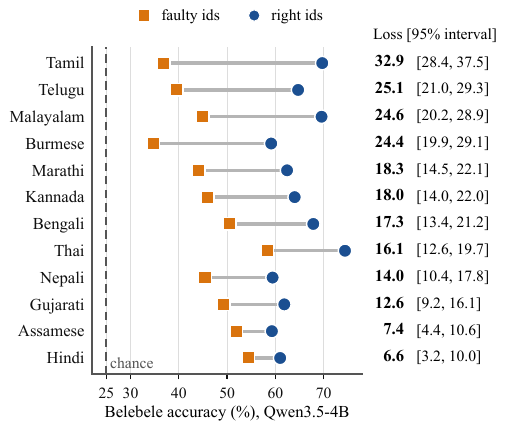}
\caption{Belebele accuracy (\%) of Qwen3.5-4B with right and faulty ids in the 12 high-exposure languages, sorted by loss (700 questions per language). The dashed line marks chance, 25\%; brackets give the 95\% interval of the loss. Every language loses, from 6.6 points in Hindi to 32.9 in Tamil, although only the token ids differ.}
\label{fig:cost}
\end{figure}

\textbf{Every heavily exposed language loses.} On Belebele, faulty ids lower the mean accuracy of Qwen3.5-4B over the 12 high-exposure languages from 64.5\% to 46.3\%, a loss of 18.1 points $[16.5, 19.7]$. Each language loses on its own, with an interval above zero (Fig.~\ref{fig:cost}). Tamil loses the most, falling from 69.7\% to 36.9\%, a loss of 32.9 $[28.4, 37.5]$. Hindi loses the least, 6.6 $[3.2, 10.0]$.

\textbf{The smaller models end near chance.} Qwen3.5-2B loses 14.9 points $[13.0, 16.7]$, from 45.3\% to 30.4\%, where chance is 25\%. Qwen3.5-0.8B loses only 4.4 $[3.3, 5.5]$, from 28.7\% to 24.3\%. This small loss is not robustness: the model is close to chance with right ids and has little left to lose.

\textbf{Low exposure does not guarantee safety.} Over seven low-exposure languages the 4B loses 4.1 points on average $[3.2, 5.1]$, and three of them carry the loss: Khmer 9.7 $[6.3, 13.1]$, Odia 9.1 $[6.2, 12.1]$ and Sinhala 7.7 $[4.7, 10.9]$. We resolve no loss in Shan, Punjabi, Lao or Arabic. Khmer gains only 5.9\% extra tokens, yet its loss exceeds that of Hindi, which gains 49.3\%.

\textbf{Exposure separates languages but does not rank them.} Across all 19 languages, exposure and loss have a Spearman correlation of .72 ($p = .0004$)\ifpreprint{} (Fig.~\ref{fig:exposure})\fi. Within the 12 high-exposure languages it is .25 ($p = .43$). High exposure therefore tells an evaluator that a language needs checking, not how much it has lost.

\ifpreprint
\begin{figure}[t]
\centering
\includegraphics[width=\columnwidth]{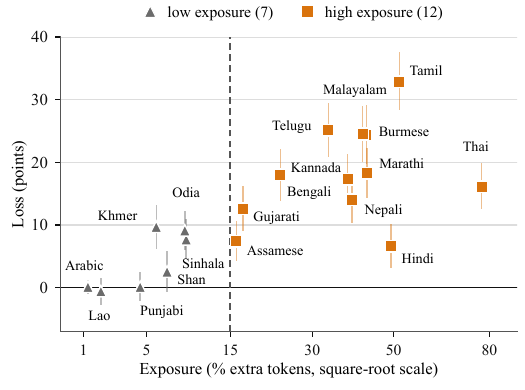}
\caption{Loss of Qwen3.5-4B on Belebele against exposure in 19 languages; bars are 95\% intervals and the dashed line is the 15\% exposure that separates the two groups. Exposure tells which languages to check, not how much they lose: Thai has the highest exposure but only a middling loss, and Khmer loses more than Hindi.}
\label{fig:exposure}
\end{figure}
\fi

\section{Why It Costs}\label{sec:cause}

\begin{figure}[t]
\centering
\includegraphics[width=\columnwidth]{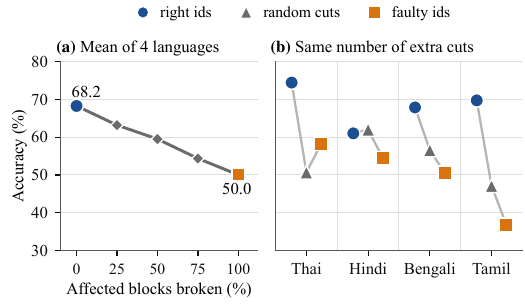}
\caption{Two controlled tests on Qwen3.5-4B, Belebele accuracy (\%). (a) Accuracy against the share of affected blocks broken, mean of Thai, Hindi, Bengali and Tamil; it falls at every step. (b) Accuracy with right ids (circles), with the same number of extra tokens from random cuts (triangles), and with faulty ids (squares). Intervals are in the text and in Appendix~\ref{sec:s-lang}. On average random cuts reproduce most of the loss, but Thai suffers more from random cuts than from the fault, and Hindi suffers only from the fault.}
\label{fig:cause}
\end{figure}

\textbf{More broken text costs more.} Languages differ in many ways besides exposure, so we vary the dose inside a language. In Thai, Hindi, Bengali and Tamil we break 0, 25, 50, 75 or 100\% of the affected blocks and leave the rest intact; a block is affected if the two splitting rules give it different ids. Mean accuracy of the 4B falls at every step: 68.2, 63.2, 59.5, 54.4 and 50.0\% (Fig.~\ref{fig:cause}(a)). The fitted loss from 0 to 100\% is 18.1 points $[16.0, 20.0]$.

\textbf{Most of the average loss comes from cutting at all.} The fault does two things: it splits text into more tokens, and it places the splits before combining marks. To separate them, we give each item the same number of extra tokens but cut at random places: between characters, not before a mark, and inside a character only when no other place is left. In these four languages the fault costs 18.2 points $[16.3, 20.2]$. Random cuts cost 14.1 $[11.8, 16.5]$. The remaining 4.1 $[1.7, 6.4]$ depend on where the cuts fall (Fig.~\ref{fig:cause}(b)).

\textbf{The average hides two exceptions.} Tamil and Bengali follow it: random cuts hurt, and the fault hurts more, by 10.3 points $[5.9, 14.6]$ and 6.0 $[1.8, 10.3]$. Thai goes the other way. Its accuracy is 74.4\% with right ids, 58.3\% with faulty ids and 50.7\% with random cuts, so the fault is the milder damage by 7.6 $[3.3, 11.8]$. In Hindi we resolve no loss from random cuts: accuracy is 61.0\% with right ids and 62.0\% with random cuts, against 54.4\% with the fault. For Hindi, the position of the cuts accounts for the loss we can resolve.

\textbf{What this does not show.} The control uses one random seed, four languages and one model. The split between 14.1 and 4.1 points is an average over languages that disagree, not a constant to carry to other languages. Nor does the control say why extra cuts hurt: they make the input longer and also change which tokens the model reads, and we do not separate the two.

\section{Rankings Move}\label{sec:rank}

\textbf{The best model becomes the third.} We rank seven models by mean accuracy over the 12 high-exposure languages of Belebele. Three are Qwen3.5 models; the ids of the other four, from the Qwen3~\cite{qwen3}, Gemma~3~\cite{gemma3} and Gemma~4 families, do not change. With right ids Qwen3.5-4B leads. With faulty ids it falls behind Qwen3-4B and gemma-3-4b-it (Table~\ref{tab:rank}\ifpreprint; Fig.~\ref{fig:rank}\fi). Its margin over Qwen3-4B goes from $+4.9$ $[2.2, 7.6]$ to $-13.2$ $[-16.2, -10.2]$ points, and its margin over gemma-3-4b-it from $+9.8$ $[6.2, 13.4]$ to $-8.3$ $[-11.7, -4.9]$. This test on the mean is post hoc (Section~\ref{sec:method}).

\begin{table}[t]
\caption{Mean accuracy (\%) over 12 languages of Belebele, and rank among seven models. Only the ids of the Qwen3.5 models differ between the two arms. The leader under right ids is third under faulty ids.}
\label{tab:rank}
\centering\small
\begin{tabular}{lcccc}
\toprule
 & \multicolumn{2}{c}{Right ids} & \multicolumn{2}{c}{Faulty ids} \\
\cmidrule(lr){2-3}\cmidrule(lr){4-5}
Model & Acc. & Rank & Acc. & Rank \\
\midrule
Qwen3.5-4B & 64.5 & 1 & 46.3 & 3 \\
Qwen3-4B & 59.5 & 2 & 59.5 & 1 \\
gemma-3-4b-it & 54.6 & 3 & 54.6 & 2 \\
gemma-4-E2B-it & 45.5 & 4 & 45.5 & 4 \\
Qwen3.5-2B & 45.3 & 5 & 30.4 & 5 \\
Qwen3-1.7B & 29.2 & 6 & 29.2 & 6 \\
Qwen3.5-0.8B & 28.7 & 7 & 24.3 & 7 \\
\bottomrule
\end{tabular}
\end{table}

\ifpreprint
\begin{figure}[t]
\centering
\includegraphics[width=\columnwidth]{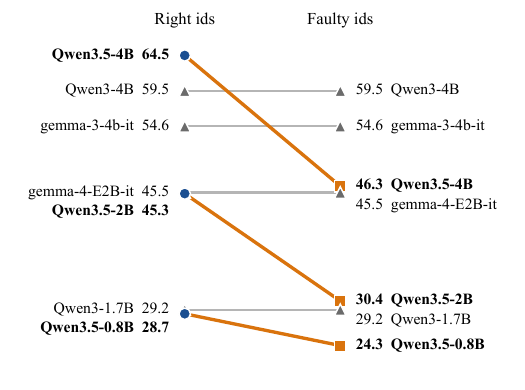}
\caption{Mean accuracy (\%) over the 12 high-exposure languages of Belebele under the two sets of ids. The models of other families stay where they are; Qwen3.5-4B falls below two of them, although no model has changed.}
\label{fig:rank}
\end{figure}
\fi

\textbf{Ten comparisons reverse in single languages.} We compare each Qwen3.5 model with every other model in each language, 180 comparisons in all, using simultaneous 95\% intervals. In 10 of them the lead is resolved under both sets of ids and has the opposite sign. In 58 the lead is resolved under one set only, and in 5 the order flips without being resolved. The 180 comparisons share models and passages, so they are not independent, and the counts are not a rate.

\textbf{All ten reversals involve the 4B model.} It loses its lead over Qwen3-4B in Tamil, Burmese, Malayalam, Telugu, and Kannada; over gemma-3-4b-it in Tamil, Burmese, Malayalam, and Telugu; and over gemma-4-E2B-it in Burmese. The two smaller Qwen3.5 models keep their rank on the mean.

\section{A Published Comparison}\label{sec:published}

\textbf{A recent study can be checked because it states its versions.} \citet{du2026lost} compare 25 tuned decision models and 3 untuned bases on 17 tasks in 14 languages. For the untuned bases they report a Tamil loss from English of 3.9 points for Gemma~4, 16.3 for Qwen3.5, and 21.4 for Qwen3.8, and they read the difference as coming from pre-training. Their appendix states that the untuned bases and most tuned models ran on Transformers 5.17.0, a release in the faulty window. The release raises no error or warning, so nothing in their runs would have pointed the authors to the fault.

\textbf{Eight of ten published Qwen models receive faulty ids in that release.} We tokenized 200 Tamil passages with each. All eight Qwen3.8 models get faulty ids on all 200, and both Qwen3.5 models get right ids. The reported Tamil loss is 13.6 to 17.8 points for the eight and 4.3 and 4.8 for the two. This pattern fits the fault but does not establish it, because the ids are confounded with the base family: every model with faulty ids is a Qwen3.8 model.

\textbf{We therefore change the ids and hold the model fixed.} We run the untuned Qwen3.8-27B with right ids (4.57.6) and faulty ids (5.17.0), and the untuned gemma-4-31B-it, whose ids are the same in 5.17.0 and in today's release. The tasks are XCOPA, our primary task, SIB-200, and Belebele. We fixed the rules before computing any score: the test passes if right ids shrink the difference by at least 25\%, with an interval above zero. The measure is the extra Tamil loss of Eq.~\eqref{eq:extra}.

\begin{table*}[t]
\caption{Accuracy (\%) of Qwen3.8-27B and gemma-4-31B-it in English (En) and Tamil (Ta), and the extra Tamil loss of Qwen in points, with 95\% intervals. Differences are taken before rounding. Right ids shrink the extra Tamil loss by 75.3\% to 93.5\%, depending on the task; on Belebele a resolved 8.1 points remain.}
\label{tab:contrast}
\centering\footnotesize
\setlength{\tabcolsep}{4.2pt}
\begin{tabular}{lccccccccc}
\toprule
 & & \multicolumn{3}{c}{Qwen3.8-27B} & \multicolumn{2}{c}{gemma-4-31B-it} & \multicolumn{2}{c}{Extra Tamil loss} & \\
\cmidrule(lr){3-5}\cmidrule(lr){6-7}\cmidrule(lr){8-9}
Task & $n$ & En & Ta, right & Ta, faulty & En & Ta & Faulty ids & Right ids & Shrinkage (\%) \\
\midrule
XCOPA (primary) & 500 & 99.6 & 92.6 & 61.0 & 99.8 & 95.0 & 33.8 & 2.2 & 93.5 \\
 & & & $[90.2, 94.8]$ & $[56.6, 65.2]$ & & $[93.0, 96.8]$ & $[29.2, 38.6]$ & $[-0.2, 4.8]$ & $[86.2, 100.7]$ \\
\addlinespace
SIB-200 & 1,004 & 87.5 & 86.2 & 78.1 & 88.2 & 88.0 & 9.3 & 1.2 & 87.1 \\
 & & & $[84.0, 88.2]$ & $[75.5, 80.6]$ & & $[86.0, 90.0]$ & $[6.7, 11.9]$ & $[-0.7, 3.1]$ & $[69.8, 109.1]$ \\
\addlinespace
Belebele & 900 & 96.0 & 77.7 & 53.0 & 96.7 & 86.4 & 32.8 & 8.1 & 75.3 \\
 & & & $[74.9, 80.4]$ & $[49.6, 56.4]$ & & $[84.0, 88.7]$ & $[28.9, 36.6]$ & $[5.3, 10.9]$ & $[67.8, 83.1]$ \\
\bottomrule
\end{tabular}
\end{table*}

\textbf{Most of the difference between the two families disappears with right ids.} On XCOPA the extra Tamil loss falls from 33.8 to 2.2 points, a shrinkage of 93.5\% $[86.2, 100.7]$ (Table~\ref{tab:contrast}; Fig.~\ref{fig:contrast}\ifpreprint\else{} in the appendix\fi). It shrinks by 87.1\% on SIB-200 and by 75.3\% on Belebele. On XCOPA and SIB-200 the remainder is not resolved from zero. The XCOPA loss is not a mere preference for one answer letter. Such a preference alone would leave the scores of items with key A and key B as separable as before, yet the area under the ROC curve between them drops from .98 with right ids to .64 with faulty ids.

\ifpreprint
\begin{figure}[t]
\centering
\includegraphics[width=\columnwidth]{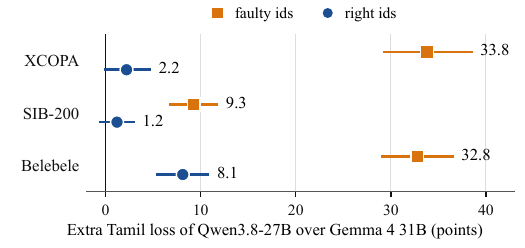}
\caption{Extra Tamil loss of Qwen3.8-27B over gemma-4-31B-it, in points, under faulty and right ids. Markers show the estimate and bars its 95\% interval. With right ids the difference between the families is not resolved on XCOPA or SIB-200, and 8.1 points remain on Belebele.}
\label{fig:contrast}
\end{figure}
\fi

\textbf{A real Tamil gap remains.} On Belebele, Qwen still loses 8.1 $[5.3, 10.9]$ points more than Gemma with right ids. Its own gap between English and Tamil falls from 43.0 $[39.4, 46.7]$ to 18.3 $[15.7, 21.1]$ points. The release thus accounts for 57\% $[51.6, 62.9]$ of that gap, and 18 points have another source. Pre-training may be that source; we did not test it.

\textbf{Tamil is the severe case for this model.} On Belebele in Thai, faulty ids cost the 27B model 3.1 $[1.2, 4.9]$ points, and in Hindi the loss of 1.7 $[-0.4, 3.7]$ is not resolved.

\textbf{We neither reproduce nor explain the size of the published loss.} We did not score the tuned models, and our question wording differs from the authors'. Their table shows no Tamil loss on SIB-200, whereas we measure one with faulty ids, so the two setups are not interchangeable. The 57\% applies to our Belebele run and not to their 21.4 points. We have not contacted the authors. Our result is narrower: under the release they state, a contrast of this kind can arise largely from token ids and still look like a property of the models.

\section{How Far It Reaches}\label{sec:reach}

We now ask whether other models lose accuracy when only the release changes, and whether English scores reveal it.

\begin{table*}[t]
\centering
\caption{Other models whose ids change between their own release (4.57.6) and today's release (5.27.1), with the same weights. Scores are $\times 100$; the loss is in points, with a 95\% interval where we computed one. The models were chosen \emph{because} their ids change, so the table shows that such losses exist, not how common they are. Changed ids do not always cost accuracy (last two rows). For Yi-6B-Chat we give only the loss.}
\label{tab:parents}
\footnotesize
\setlength{\tabcolsep}{2.8pt}
\begin{tabular}{lllrrr@{\ }l}
\toprule
Model & Task & Metric & Right ids & Today & \multicolumn{2}{l}{Loss} \\
\midrule
OpenMed PharmaDetect 278M & BC5CDR-chem & entity F1 & 88.1 & 0.6 & 87.5 & \\
Multilingual MiniLM (ONNX) & STS-B, 10 languages & Spearman & 80.2 & 26.3 & 53.9 & $[50.7, 57.0]$ \\
e5-mistral-7b-instruct (4-bit) & SciFact & nDCG@10 & 76.4 & 23.1 & 53.3 & $[48.1, 58.5]$ \\
HyperCLOVAX 1.5B (GGUF) & GSM8K & accuracy & 66.4 & 27.9 & 38.5 & $[35.3, 41.6]$ \\
A.X-4.0-Light (4-bit) & GSM8K & accuracy & 88.9 & 70.3 & 18.7 & $[16.4, 21.0]$ \\
radlab Polish cross-encoder & CDSC-R & Spearman & 86.2 & 72.5 & 13.6 & $[11.0, 16.3]$ \\
jina-reranker-v1-turbo-en & SciFact & nDCG@10 & 72.8 & 64.4 & 8.4 & $[5.7, 11.3]$ \\
bert-fa-zwnj-base (Persian) & masked word & accuracy & 55.1 & 48.5 & 6.6 & $[5.1, 8.0]$ \\
Indonesian RoBERTa sentiment & SmSA & macro F1 & 91.0 & 87.8 & 3.2 & $[0.7, 6.0]$ \\
Yi-6B-Chat & Belebele, En.\ and Chinese & accuracy & -- & -- & 0.0 & $[-0.7, 0.7]$ \\
potion-base-8M & STS-B, English & Spearman & 75.4 & 75.4 & $-0.0$ & \\
\bottomrule
\end{tabular}
\end{table*}

\textbf{Other models lose accuracy too, but English often shows it.} Nine of the eleven models in Table~\ref{tab:parents} score lower under today's release than under their own, by 3.2 to 87.5 points, on tasks that include STS-B~\cite{stsb}, SciFact~\cite{scifact}, and GSM8K~\cite{gsm8k}. Many also break in English: the English score of the multilingual MiniLM falls from 84 to 16. A test in English would catch those models. It would not catch the Qwen3.5 fault.

\textbf{One case is invisible in English today.} The Persian model is the only one in Table~\ref{tab:parents} whose English ids are identical in both releases. It comes from a small second search, declared secondary before any score, that held two parents; the other, a translation model, is not damaged. Today's release drops the zero-width non-joiner, a character that Persian uses inside words. Masked words within three tokens of one lose 18.5 points $[14.8, 22.2]$; the others lose 0.7 $[-0.3, 1.7]$. The loss sits where the character is missing.

\begin{table}[t]
\centering
\caption{Loss on Belebele (points, 95\% interval) under the ids of a release between a model's own and today's: English, and the mean over the same 12 languages. Granite~4.1 and OLMo~3 repeat the pattern of Qwen3.5 in a milder form. DeepSeek breaks in English too, and EXAONE is not harmed although its ids change.}
\label{tab:families}
\footnotesize
\setlength{\tabcolsep}{2pt}
\begin{tabular}{@{}llll@{}}
\toprule
Model & English & Mean of 12 & En.\ ids \\
\midrule
Qwen3.5-4B & 0 & 18.1 $[16.5, 19.7]$ & same \\
Granite-4.1-3b & $-0.3$ $[-1.2, 0.6]$ & 2.8 $[2.0, 3.5]$ & change \\
OLMo-3-7B & $-0.3$ $[-1.6, 0.9]$ & 2.4 $[1.3, 3.3]$ & change \\
DeepSeek-R1 8B & 25.1 $[21.5, 28.7]$ & 10.7 $[7.7, 13.7]$ & change \\
EXAONE-3.5-2.4B & 0.0 $[0.0, 0.0]$ & $-0.1$ $[-0.7, 0.5]^{*}$ & 5 change \\
\bottomrule
\end{tabular}

\smallskip
\raggedright\footnotesize $^{*}$Mean of the six languages in which at least half of the inputs change. Faulty ids, top to bottom: releases 5.16.1, 5.4.0, 5.0.0, 5.16.1, 5.3.0. Qwen3.5: 700 test questions; others: 900. DeepSeek: R1-Distill-Llama.
\end{table}

\textbf{Two other families show a milder form in earlier releases.} In two scans, the larger over 1,241 distinct tokenizers in seven releases, we looked for faults that came and went, and scored six affected models (Table~\ref{tab:families}; two more, close to chance, are in Appendix~\ref{sec:s-failed}). With the ids of release 5.4.0, Granite-4.1-3b loses 2.8 points on average over the 12 high-exposure languages, and resolved losses in Tamil (8.2 $[5.6, 10.9]$), Thai, Marathi and Malayalam. With those of 5.0.0, OLMo-3-7B-Instruct~\cite{olmo3} loses 2.4 points, and resolved losses in Tamil (10.1 $[6.9, 13.4]$), Thai, Marathi, Hindi and Bengali. The English score of neither model moves. The harm is not general: OLMo~3 loses nothing resolved in the other seven languages, and in nine further ones, among them Japanese, Chinese and French, it scores 1.5 points \emph{higher} on average with the faulty ids $[0.6, 2.3]$.

\textbf{One old rule explains both.} The affected releases load these two models with the splitting rule of GPT-2 instead of their own. Putting that rule into each model's \texttt{tokenizer.json} reproduces the faulty ids on 900 of 900 questions in every language we scored. It also moves some English splits, so both families fail our rule that English ids be identical, and we do not count them as further cases of the Qwen3.5 kind. A check of English \emph{ids} would have caught them; a check of English \emph{scores} would not. Both load correctly again in release 5.9.0.

\textbf{Changed ids need not hurt, and some faults spare no language.} In EXAONE-3.5-2.4B~\cite{exaone35} most inputs change in six languages, and we resolve no mean loss. DeepSeek-R1-Distill-Llama-8B~\cite{deepseekr1} is the opposite case, a fault that users have reported~\cite{hfissue45488}: with the ids of 5.16.1 its English accuracy falls from 65.7\% to 40.6\%, and its mean over the 12 languages from 34.0\% to 23.3\%, which is chance. An English test exposes it at once.

\begin{table}[t]
\centering
\caption{Three tests that failed. Each rule was set in advance. We found no further hidden harm in today's release, and neither the check nor the fix is reliable enough to recommend as a remedy.}
\label{tab:failed}
\footnotesize
\setlength{\tabcolsep}{3pt}
\begin{tabular}{@{}>{\raggedright\arraybackslash}p{0.32\columnwidth}>{\raggedright\arraybackslash}p{0.28\columnwidth}>{\raggedright\arraybackslash}p{0.34\columnwidth}@{}}
\toprule
Test & Rule set in advance & Result \\
\midrule
Harm today that English does not show, outside Qwen3.5 & At least 3 damaged parents & 0 damaged among the 8 parents in the frame \\
\addlinespace
Check with one sentence per script, 56 unseen parents & Finds 95\%, and 20 points more than English & Finds 73.2\%, and 19.6 points more than English \\
\addlinespace
Fix: trust the model's own \texttt{tokenizer.json} & Right for 98\% & 97.6\% (581/595) and 97.4\% (482/495) on two unseen sets \\
\bottomrule
\end{tabular}
\end{table}

\textbf{Three of our own tests failed} (Table~\ref{tab:failed}; Appendix~\ref{sec:s-failed}). First, we searched today's release for more harm that English does not show. We found no damaged parent model among the eight outside the Qwen3.5 family that remained in the frame. Three of the eight had no natural input whose ids change, and one could not be scored. In EXAONE-3.5-2.4B all 900 Chinese inputs change, yet the loss is $-0.3$ $[-1.7, 1.0]$.

Second, we tested whether one sentence per script detects a changed tokenizer. It finds 73.2\% of the changed models where we required 95\%, and beats the same number of English sentences by 19.6 points where we required 20. All the English text we had finds as many. The check raised no flag on 2,589 unchanged models.

Third, we tested a simple fix: when the library and the model's own \texttt{tokenizer.json} disagree, trust the file. It falls just below the required 98\% on both unseen sets. Known exceptions are the language arguments of Whisper and the lowercasing of Siglip2.

\section{Discussion}\label{sec:discussion}

\textbf{What to report.} We recommend that a multilingual evaluation state three things about its tokens:
\begin{enumerate}
\item the release of the library that produced the ids, and of any serving tool that pins it;
\item a hash of the token ids of the evaluated inputs, so that two groups can confirm that their models read the same input;
\item whether those ids match the ones given by the model's own tokenizer file, and where they differ.
\end{enumerate}
Few papers state the release. We searched the text of 1,671 recent cs.CL papers whose abstracts name an affected language. Of the 248 that name a Qwen3.5 to Qwen3.9 model, at most 20 state a Transformers or vLLM version. The hash shows that two sets of ids differ, but not which set is right. The comparison with the file addresses that question, with the exceptions given in Section~\ref{sec:reach}, so a mismatch is a reason to look and not a verdict. This is a recommendation for reporting; we have not evaluated it as a remedy.

\section{Conclusion}\label{sec:conclusion}

A model's score belongs to its weights and to the token ids it is given, and a library release can change the second without a message. For Qwen3.5, the fault that entered in release 5.6.0 left English ids identical and cost the 4B model 18.1 points on average over 12 languages, enough to move it from first to third among seven models. In the four languages where we tested the cause, most of the average cost comes from cutting words into more pieces: random cuts of the same number already cost 14.1 of 18.2 points. In our rerun of a published comparison, right ids removed most of the extra Tamil loss of Qwen3.8 relative to Gemma~4 on all three tasks, yet an 18-point gap between Tamil and English remained on Belebele. The same kind of loss, smaller and again absent from the English score, appears in two other families under earlier releases. Telling a weakness of the model from a fault of the library requires knowing which ids the model read.

\section*{Limitations}

The main cost result rests on one model family, Qwen3.5; the two milder cases, Granite~4.1 and OLMo~3, fail our rule on English ids. Most of our evidence comes from one benchmark, Belebele~\cite{belebele}, scored by the next token and not by generated answers. For the models we scored, the fault concerns scores produced with releases 5.6.0 to 5.17.0, not later ones. In the published comparison we scored two untuned models and none of the tuned ones. The question wording there is ours, and we neither reproduce nor explain the size of the loss that the authors report. The literature audit is a pattern search that we did not check by hand, and we confirmed one affected case; it does not measure how many papers are affected. We chose the other families because their ids change, and we could not score the largest ones, so nothing here says how common the harm is. OLMo~3 and DeepSeek ran with 8-bit and 4-bit weights, and the DeepSeek model is a distilled one with its thinking turned off.

\section*{Use of AI Assistance}
AI agents based on Claude models (Anthropic) assisted substantially with the experiments, the analysis code, the figures, the literature search and the drafting of this paper. The authors are responsible for its content.
\bibliography{references}
\clearpage
\appendix
\renewcommand{\topfraction}{.95}\renewcommand{\dbltopfraction}{.95}\renewcommand{\bottomfraction}{.8}
\renewcommand{\textfraction}{.05}\renewcommand{\floatpagefraction}{.8}\renewcommand{\dblfloatpagefraction}{.8}
\setcounter{topnumber}{4}\setcounter{dbltopnumber}{3}\setcounter{totalnumber}{6}
\raggedbottom
\setlength{\tabcolsep}{4pt}
\section{Protocols and Changes}\label{sec:s-protocol}

We wrote a rule for each test before reading its scores, and we list every later change. Tables~\ref{tab:s-protocol-a} and~\ref{tab:s-protocol-b} give the question, the rule, the time of freezing and the outcome. All freezing dates are in 2026. ``Frozen 24 Dec, before scores'' means before any score of that experiment existed; it does not mean that nothing was known, and we say below what was. Scores are in points (percentage points or metric $\times 100$) with 95\% intervals.

\begin{table*}[t]
\caption{Experiments on the cost of the fault and on models outside it, with the rule fixed in advance. Most rules on the cost study were met; the outcome column also records where a result is mixed.}
\label{tab:s-protocol-a}
\centering\footnotesize
\setlength{\tabcolsep}{4pt}
\begin{tabular}{@{}>{\raggedright\arraybackslash}p{0.13\textwidth}>{\raggedright\arraybackslash}p{0.18\textwidth}>{\raggedright\arraybackslash}p{0.23\textwidth}>{\raggedright\arraybackslash}p{0.14\textwidth}>{\raggedright\arraybackslash}p{0.22\textwidth}@{}}
\toprule
Experiment & Question & Rule fixed in advance & Frozen & Outcome \\
\midrule
Cost per language, Qwen3.5 & Do faulty ids lower accuracy? & Mean loss over the chosen languages: harm if the interval is above 0 and the mean is at least 3 points; ``real but small'' if above 0 and below 3 & 24 Dec, before scores & Harm. 4B: 18.1 $[16.5, 19.7]$; 2B: 14.9 $[13.0, 16.7]$; 0.8B: 4.4 $[3.3, 5.5]$ \\
\addlinespace
Dose within a language & Does loss grow with the share of affected blocks? & Slope above 0 & 24 Dec, before scores; moved from 2B to 4B before scores & Met: 18.1 $[16.0, 20.0]$ from 0\% to 100\% \\
\addlinespace
Random-cut control & Is it the marks, or any extra cut? & Random cuts minus fault (accuracy), interval above 0: marks matter beyond extra cuts; otherwise extra cuts explain the harm & 24 Dec, before scores; redesigned before scores & Met on the mean of 4 languages: fault 4.1 $[1.7, 6.4]$ worse. Thai goes the other way \\
\addlinespace
Exposure against loss & Does exposure predict the size of the loss? & Spearman correlation, supporting evidence only & 24 Dec, before scores & .72 over 19 languages; .25 over the 12 high-exposure ones ($p$ .43) \\
\addlinespace
Model ranking & Does the order of models change? & A change counts only if both differences are resolved, with opposite signs; simultaneous intervals & 24 Dec, before scores (descriptive) & 10 reversals and 58 one-arm leads in 180 comparisons \\
\addlinespace
Models with changed ids, first set & How often does the release of today lower a score for popular models whose ids change? & A model loses if the loss is at least 1.0 and its interval is above 0; pass if at least 5 owners (of 8 or more) and 3 of 4 new runs lose & 24 Dec, before new runs; two outcomes already known & Pass, with nothing to spare: 5 of 10 owners and 3 of 4 new runs lose. PharmaDetect 87.5, MiniLM 53.9, e5-mistral 53.3, HyperCLOVAX 38.5, potion $-0.0$ \\
\addlinespace
Models with changed ids, further set & The same, for more parent models & Damage: loss at least 2 points, interval above 0, Holm correction over parents & 24 Dec, before scores & jina 8.4, Polish cross-encoder 13.6 and A.X 18.7 are damaged (all $p < .001$); Yi 0.0 is not. Indonesian sentiment loses 3.2 but is not a new parent \\
\bottomrule
\end{tabular}
\end{table*}

\begin{table*}[t]
\caption{Experiments on a published comparison and on the reach of the fault. Three tests fell short of their bars (harm that English does not show, the multi-script check and the tokenizer-file fix), and they stay reported as failures.}
\label{tab:s-protocol-b}
\centering\footnotesize
\setlength{\tabcolsep}{4pt}
\begin{tabular}{@{}>{\raggedright\arraybackslash}p{0.13\textwidth}>{\raggedright\arraybackslash}p{0.18\textwidth}>{\raggedright\arraybackslash}p{0.23\textwidth}>{\raggedright\arraybackslash}p{0.14\textwidth}>{\raggedright\arraybackslash}p{0.22\textwidth}@{}}
\toprule
Experiment & Question & Rule fixed in advance & Frozen & Outcome \\
\midrule
Tamil gap, Belebele, Qwen3.8-27B & How much of the English--Tamil gap comes from the release? & Share explained: interval above 50\% means ``most'', above 0 means ``part'', else the published reading stands & 25 Dec, before any 27B score; smaller-model results known & ``Most'': 57\% $[51.6, 62.9]$; an 18.3-point gap remains \\
\addlinespace
Published contrast, XCOPA primary & Does the extra Tamil loss against Gemma shrink with right ids? & Shrinkage at least 25\% with interval above 0; fail if there is no contrast with faulty ids & 25 Dec, before scores of this experiment; primary task changed before scores & Pass: 93.5\% $[86.2, 100.7]$. SIB-200 87.1\%, Belebele 75.3\% (secondary) \\
\addlinespace
Harm that English does not show & Outside Qwen3.5, do parents whose ids change lose in another language? & Damage: loss at least 2 points, interval above 0. Pass at 3 or more parents, fail at 0--1, inconclusive at 2 & 25 Dec, before scores; failure expected in writing & \textbf{Fail}: 0 of 8 parents damaged; 3 had no changed natural input and 1 was not scorable \\
\addlinespace
The same, second frame & Parents with identical English ids and a change in a named language & Same damage rule; secondary, cannot replace the test above & 25 Dec, frame before scores; tasks before its scores & 2 parents qualified. Persian BERT loses 6.6 $[5.1, 8.0]$; MADLAD-400-3B, Maltese, $-0.1$ $[-0.3, 0.2]$, is not damaged \\
\addlinespace
Multi-script check & Does one sentence per script find what English sentences miss? & Detect at least 95\% and at least 20 points more than the same number of English sentences & 25 Dec, before this test & \textbf{Fail}: 73.2\% against 53.6\%, gain 19.6 \\
\addlinespace
In-between releases, Granite & Is there a family, apart from Qwen3.5, harmed in some release but not in English? & English ids identical, another language changes, loss at least 2 points with interval above 0 & 25 Dec, stated before the result was read & Loss 2.8 $[2.0, 3.5]$, but some English ids change, so the rule is not met \\
\addlinespace
In-between releases, wider scan & Is there a further family of the Qwen3.5 kind? & The same rule on 900 questions; for OLMo, the mean of the 12 high-exposure languages & 25 Dec, before the scan; list of models before any of their scores & No family meets it. OLMo~3 loses 2.4 $[1.3, 3.3]$ but its English ids change; EXAONE $-0.1$ $[-0.7, 0.5]$ \\
\addlinespace
Trust the model's own tokenizer file & Does this reproduce the right ids? & At least 98\% on unseen models & Before the first unseen set was scored; patch changed once between the two sets & \textbf{Fail}: 97.6\% (581/595) and 97.4\% (482/495) \\
\bottomrule
\end{tabular}
\end{table*}

\subsection{What was known when rules were frozen}
\textbf{First set of changed-id models.} We revised this protocol after a critical internal review and after inspecting token ids, never after a new score. Two outcomes were already known: the drug-name tagger lost almost all of its F1, and an Indonesian part-of-speech tagger did not lose. Two of the ten owners publish copies of one parent. Counted as one, 4 of 9 lose, and the owner rule would miss. The Indonesian sentiment model of the further set shares its parent with this tagger, so we do not count it as a new parent.

\textbf{Contrast experiments.} The Tamil-gap rule was written knowing the published table~\cite{du2026lost}, which ids of the published Qwen models are wrong, and our results for the three smaller Qwen3.5 models. The later XCOPA experiment was designed after the Qwen3.8-27B Belebele result was in.

\textbf{Reach experiments.} The ids of the census models on a few short strings were known when the last rules were written. No scores of these tests were.

\subsection{Amendments and restarts}
\textbf{Changes to the cost study, all before scores.} The dose test and the random-cut control run on the 4B model. The decision rule for the control, the random seeds and the two-sided 95\% level were written down. Languages chosen with the 4B model hold for all models, and no passage is in both the selection and test parts.

\textbf{Random cuts were redesigned before scores.} Cutting only between whole characters could not supply enough extra tokens in Hindi and Tamil. The control now splits tokens into two existing tokens, between characters first and inside a character only when no other place is left, with the same method in all four languages.

\textbf{The rule for rival models was changed before scores.} The literal rule (open, at most 4B parameters, most downloaded) selects small English-centric models that cannot do the task in these languages. We replaced them with models that claim many languages: Qwen3-4B, Qwen3-1.7B, gemma-4-E2B-it and gemma-3-4b-it. Before any rival score we checked that their ids do not change between the releases compared. gemma-4-E2B-it does not load in 4.57.6, so its reference is 5.27.1.

\textbf{The first 4B run ran out of GPU memory.} It stopped before any language was saved and was restarted with smaller batches. The secondary 2B model had already been scored and seen.

\textbf{The test on the mean ranking is post hoc.} The frozen rule compares models language by language.

\textbf{The 27B Tamil-gap run was restarted.} The first start ran out of system memory before any score was saved or seen. The loader then opened one weight file at a time (checked to give the same answers on the 4B model) and used smaller groups. The rule did not change.

\textbf{The primary contrast task changed from SIB-200 to XCOPA.} After freezing, a closer reading of the published results showed no Tamil loss on SIB-200~\cite{sib200}, so there was nothing to shrink on that task. XCOPA~\cite{xcopa}, where they report a loss and the Tamil text is human-made, became primary before any score of this experiment. SIB-200 and Belebele~\cite{belebele} were still run and are reported. The pass rule did not change.

\textbf{Further runs ran out of memory or died.} A first Qwen3.8-27B contrast run and a summarization run were started together, both ran out of GPU memory, and no score of either was saved or seen; we reran them one after the other. A first Gemma run died without a message, cause unknown, before any accuracy of either model was read. Its loader now reads one tensor at a time (checked equal on 12 tensors). Batching short texts of equal length changed Gemma's logits slightly, so Gemma is scored one text at a time.

\textbf{Task definitions and two exclusions.} The task for each parent model in the reach test was fixed before its score; for the Japanese model and the Russian summarizer we set the metric after seeing inputs only. One Chinese encoder is not scorable: its file has no prediction head, so the library fills one with random weights. A first attempt ran with that random head; no number was read and the output was deleted. EXAONE-3.5 needed two edits to its own code file to run at all, applied equally to both arms.

\textbf{Second reach frame.} The plan was a random draw of 12 parents. Only two qualified, so both were used.

\section{Prompts and Scoring}\label{sec:s-prompts}

Only the token ids differ between arms. Each prompt string is built once, turned into ids by each release under test, and scored by one model environment with one set of weights.

\textbf{Belebele with Qwen3.5.} Rows are sorted by passage link and question number. The chat format is written out, with an empty thinking block. The text in angle brackets is replaced per item:

\par\vspace{\baselineskip}
\noindent\begin{minipage}{\columnwidth}\footnotesize
\begin{verbatim}
<|im_start|>user
<passage>

<question>
A. <answer 1>
B. <answer 2>
C. <answer 3>
D. <answer 4>

Answer with A, B, C or D.<|im_end|>
<|im_start|>assistant
<think>

</think>

\end{verbatim}
\end{minipage}
\smallskip

\textbf{Read-out.} We take the logits of the next token after the last prompt token and choose the highest among the ids of \texttt{A}, \texttt{B}, \texttt{C} and \texttt{D}. No text is generated. Accuracy is the share of items where this choice equals the gold answer.

\textbf{Other models on Belebele.} Each rival model gets the same user text inside its own chat template, rendered with thinking off, and its own ids for the four letters. Yi-6B-Chat gets the same user turn without the thinking block; its score averages English and Simplified Chinese. Granite, EXAONE, OLMo, SmolLM2, DeepSeek and Gemma likewise use their own chat text; for the first five the last line of the user turn is ``Answer with only the letter of the correct answer.''

\textbf{Published-contrast prompts.} For XCOPA and SIB-200 we use the system and user frame of the public Decision Index code (commit \texttt{f8552a13b643}) with thinking off. Belebele keeps our own prompt, above, for both models. Line breaks in the system message are added here for display:

\par\vspace{\baselineskip}
\noindent\begin{minipage}{\columnwidth}\footnotesize
\begin{verbatim}
System: You are a decision engine. Read the
state, then answer the question by replying with
exactly one option key from the list. Do not
explain.

User:
State:
<state>

Question:
<question>

Options:
A: <option 1>
B: <option 2>

Reply with exactly one option key.
\end{verbatim}
\end{minipage}
\smallskip

The question wording for XCOPA and SIB-200 is not in their public code and is ours, in English for both languages. For XCOPA the state is the premise, the question is ``What was the cause of this?'' or ``What happened as a result of this?'', and the options are the two choices. Tamil XCOPA is paired item by item with the English COPA~\cite{copa} test set. For SIB-200 the state is the sentence, the question is ``What is the topic of this text?'', and options A to G are science/technology, travel, politics, sports, health, entertainment and geography. The answer is the highest-scoring option key.

\textbf{Tasks on other models.} Each model follows its model card where one gives a format.
\begin{itemize}
\item GSM8K~\cite{gsm8k}: the model's chat format, greedy decoding, at most 400 new tokens, the last number is the answer. For A.X the user turn is the question followed by ``Please reason step by step, and put your final answer after ``\#\#\#\#''.''
\item STS-B~\cite{stsb}: Spearman correlation of embedding similarity, with mean pooling over the attention mask.
\item SciFact~\cite{scifact}: nDCG@10. e5-mistral uses the card's instruction, at most 512 tokens and last-token pooling. The jina reranker reorders the BM25 top 100 with at most 1,024 tokens.
\item Sentence pairs and sentiment: at most 512 tokens.
\item Persian masked word: up to 4 whole words per Belebele passage, each a single vocabulary entry of 2 or more letters, seed 0; the full passage is context and the top-1 token must equal the word.
\end{itemize}

\textbf{Revisions.} Table~\ref{tab:s-revisions} in Appendix~\ref{sec:s-repro} lists the revisions we recorded.

\section{Statistics}\label{sec:s-stats}

All comparisons are paired: the two arms see the same items, so we resample items and keep their two outcomes together.

\textbf{Test split and bootstrap.} Belebele questions share passages, so the passage is the resampling unit. We shuffle passages with seed 11 and assign them to language selection until it holds about 200 questions; the other 700 questions are the test part. A draw samples test passages with replacement, and every question of a passage enters as often as its passage is drawn. We use 10,000 draws with seed 0, the same draws for all languages, arms and models, and report the 2.5th and 97.5th percentiles. A mean over languages is computed per item before resampling. The Tamil-gap experiment uses the same scheme on all 900 questions.

\textbf{Other units.} XCOPA and SIB-200 resample items; Belebele resamples passages (10,000 draws, seed 0). STS-B draws the same sentence pairs in all languages together. The first set of changed-id models uses 1,000 draws.

\textbf{Simultaneous intervals.} With many model pairs and languages, some differences look resolved by chance. Let $e_k$ be the observed accuracy difference of comparison $k$, $b_{kr}$ its value in draw $r$, and $s_k$ the standard deviation of $b_{kr}$ over draws. We set $c$ to the 95th percentile over draws of
\begin{equation}
  M_r=\max_k |b_{kr}-e_k|/s_k
\end{equation}
and report $e_k\pm c\,s_k$. A difference is resolved if this interval excludes 0. The family holds every pair of the seven models that includes a Qwen3.5 model, in each of the 12 languages (180 comparisons), separately for each arm. The post hoc test on the language mean applies the same method to the model pairs alone.

\textbf{Share explained.} Let $g$ be English accuracy minus Tamil accuracy. The share of the gap explained by the release is
\begin{equation}
  1-g_{\mathrm{right}}/g_{\mathrm{faulty}} .
\end{equation}

\textbf{Shrinkage.} For the published comparison, the extra Tamil loss of Qwen over Gemma in one arm is
\begin{equation}
  D=(Q_{\mathrm{En}}-Q_{\mathrm{Ta}})-(G_{\mathrm{En}}-G_{\mathrm{Ta}}),
\end{equation}
where $Q$ and $G$ are the accuracies of the two models and only $Q_{\mathrm{Ta}}$ depends on the arm. Shrinkage is $100\,(1-D_{\mathrm{right}}/D_{\mathrm{faulty}})$. It is recomputed in every draw, and it exceeds 100\% when $D_{\mathrm{right}}$ is negative.

\textbf{Exposure and dose.} Exposure is the number of extra tokens under faulty ids divided by the number of right tokens. For the dose test we split each text into the shortest stretches on whose boundaries both splitting rules agree. A stretch is affected if its two encodings differ. We give a random 0, 25, 50, 75 or 100\% of the affected stretches their faulty encoding (seed 7 combined with the language code); the two end points are required to equal the ids of the real releases. The slope is a least-squares fit of accuracy on these five levels.

\textbf{How random cuts are matched.} The control starts from the right ids of an item and splits tokens until it has exactly as many tokens as the faulty version of that item. Each split replaces one token by two vocabulary tokens whose strings join to the original, so the text does not change. Cuts fall at random places, first between characters where the right-hand piece does not start with a combining mark, and inside a character only when those places run out. We did not keep the share of cuts inside a character. The code checks for each item that the decoded text is unchanged and the token count matches. The control uses one random seed.

\section{Results per Language}\label{sec:s-lang}

\textbf{Loss in every high-exposure language.}
Qwen3.5-4B loses accuracy in all 12 high-exposure languages, and by less on average in the seven low-exposure ones (Table~\ref{tab:s-cost4b}). Tamil, our running example, falls from 69.7 to 36.9. Right ids are those of release 4.57.6 and faulty ids those of release 5.16.1. Intervals come from a paired bootstrap over passages.

\textbf{Smaller models.}
The 2B and 0.8B models were scored on the 12 high-exposure languages only (Table~\ref{tab:s-cost-small}).

\begin{table}[!t]
\centering
\caption{Qwen3.5-4B on the 700 Belebele test questions: exposure (percent extra tokens), accuracy (percent) with right and faulty ids, and loss (points) with 95\% interval. All 12 high-exposure languages (top) lose; three of the seven low-exposure ones (bottom) also lose, and four are not resolved.}
\label{tab:s-cost4b}
\footnotesize
\setlength{\tabcolsep}{3.5pt}
\begin{tabular}{lrrrrr}
\toprule
Language & Exp. & Right & Faulty & Loss & 95\% interval \\
\midrule
Thai & 77.3 & 74.4 & 58.3 & 16.1 & $[12.6, 19.7]$ \\
Tamil & 51.6 & 69.7 & 36.9 & 32.9 & $[28.4, 37.5]$ \\
Hindi & 49.3 & 61.0 & 54.4 & 6.6 & $[3.2, 10.0]$ \\
Marathi & 42.8 & 62.4 & 44.1 & 18.3 & $[14.5, 22.1]$ \\
Burmese & 42.7 & 59.1 & 34.7 & 24.4 & $[19.9, 29.1]$ \\
Malayalam & 41.8 & 69.6 & 45.0 & 24.6 & $[20.2, 28.9]$ \\
Nepali & 39.2 & 59.4 & 45.4 & 14.0 & $[10.4, 17.8]$ \\
Bengali & 38.1 & 67.9 & 50.6 & 17.3 & $[13.4, 21.2]$ \\
Telugu & 33.6 & 64.7 & 39.6 & 25.1 & $[21.0, 29.3]$ \\
Kannada & 23.6 & 64.0 & 46.0 & 18.0 & $[14.0, 22.0]$ \\
Gujarati & 17.0 & 61.9 & 49.3 & 12.6 & $[9.2, 16.1]$ \\
Assamese & 15.9 & 59.3 & 51.9 & 7.4 & $[4.4, 10.6]$ \\
\midrule
Mean of 12 & -- & 64.5 & 46.3 & 18.1 & $[16.5, 19.7]$ \\
\midrule
Sinhala & 9.1 & 65.6 & 57.9 & 7.7 & $[4.7, 10.9]$ \\
Odia & 8.9 & 67.1 & 58.0 & 9.1 & $[6.2, 12.1]$ \\
Shan & 6.9 & 33.3 & 30.7 & 2.6 & $[-0.6, 5.8]$ \\
Khmer & 5.9 & 65.3 & 55.6 & 9.7 & $[6.3, 13.1]$ \\
Punjabi & 4.5 & 63.7 & 63.6 & 0.1 & $[-2.0, 2.4]$ \\
Lao & 1.8 & 56.9 & 57.4 & $-0.6$ & $[-2.6, 1.5]$ \\
Arabic & 1.2 & 81.4 & 81.3 & 0.1 & $[-0.9, 1.1]$ \\
\midrule
Mean of 7 & -- & -- & -- & 4.1 & $[3.2, 5.1]$ \\
\bottomrule
\end{tabular}
\end{table}

\begin{table*}[!t]
\centering
\caption{Accuracy (percent) and loss (points, 95\% interval) of the two smaller Qwen3.5 models on the 12 high-exposure languages. The mean loss is positive for both; the 0.8B model starts close to chance (25), which leaves little to lose.}
\label{tab:s-cost-small}
\footnotesize
\begin{tabular}{lrrrrrrrr}
\toprule
 & \multicolumn{4}{c}{Qwen3.5-2B} & \multicolumn{4}{c}{Qwen3.5-0.8B} \\
\cmidrule(lr){2-5}\cmidrule(lr){6-9}
Language & Right & Faulty & Loss & 95\% interval & Right & Faulty & Loss & 95\% interval \\
\midrule
Thai & 58.0 & 35.6 & 22.4 & $[18.4, 26.4]$ & 39.7 & 26.1 & 13.6 & $[10.3, 16.9]$ \\
Tamil & 45.9 & 26.4 & 19.4 & $[15.6, 23.4]$ & 28.9 & 23.7 & 5.1 & $[2.3, 7.9]$ \\
Hindi & 46.1 & 32.9 & 13.3 & $[9.6, 17.1]$ & 31.0 & 23.9 & 7.1 & $[4.5, 9.8]$ \\
Marathi & 46.4 & 30.6 & 15.9 & $[12.1, 19.5]$ & 25.0 & 23.6 & 1.4 & $[0.0, 2.9]$ \\
Burmese & 43.3 & 28.0 & 15.3 & $[11.1, 19.5]$ & 25.6 & 22.6 & 3.0 & $[0.3, 5.8]$ \\
Malayalam & 44.3 & 29.6 & 14.7 & $[10.9, 18.5]$ & 26.7 & 23.7 & 3.0 & $[0.9, 5.1]$ \\
Nepali & 43.4 & 31.7 & 11.7 & $[7.9, 15.5]$ & 26.1 & 23.9 & 2.3 & $[0.9, 3.9]$ \\
Bengali & 48.6 & 29.3 & 19.3 & $[15.6, 23.0]$ & 34.1 & 24.9 & 9.3 & $[6.1, 12.4]$ \\
Telugu & 43.7 & 26.1 & 17.6 & $[13.4, 21.8]$ & 25.3 & 23.6 & 1.7 & $[0.1, 3.3]$ \\
Kannada & 43.0 & 30.1 & 12.9 & $[9.5, 16.4]$ & 28.4 & 25.7 & 2.7 & $[0.0, 5.5]$ \\
Gujarati & 38.3 & 30.7 & 7.6 & $[4.8, 10.4]$ & 24.0 & 24.1 & $-0.1$ & $[-1.6, 1.3]$ \\
Assamese & 42.7 & 34.3 & 8.4 & $[4.8, 12.0]$ & 29.1 & 25.4 & 3.7 & $[0.4, 6.9]$ \\
\midrule
Mean of 12 & 45.3 & 30.4 & 14.9 & $[13.0, 16.7]$ & 28.7 & 24.3 & 4.4 & $[3.3, 5.5]$ \\
\bottomrule
\end{tabular}
\end{table*}

\textbf{A second model family.}
Granite-4.1-3b loses on the mean of the same 12 languages while its English accuracy holds (Table~\ref{tab:s-granite}). Its English ids change a little, so it fails our rule that English ids be identical.

\begin{table}[!t]
\centering
\caption{Granite-4.1-3b on Belebele (all 900 questions), ids of release 4.57.6 (right) against 5.4.0 (faulty): accuracy (percent) and loss (points, 95\% interval). The mean over 12 languages falls while English does not; only four languages are resolved one by one.}
\label{tab:s-granite}
\footnotesize
\begin{tabular}{lrrrr}
\toprule
Language & Right & Faulty & Loss & 95\% interval \\
\midrule
English & 88.9 & 89.2 & $-0.3$ & $[-1.2, 0.6]$ \\
\midrule
Thai & 63.8 & 55.7 & 8.1 & $[5.3, 10.9]$ \\
Tamil & 62.8 & 54.6 & 8.2 & $[5.6, 10.9]$ \\
Hindi & 65.6 & 63.7 & 1.9 & $[-0.3, 4.1]$ \\
Marathi & 64.1 & 57.8 & 6.3 & $[3.8, 8.9]$ \\
Burmese & 36.0 & 35.6 & 0.4 & $[-1.2, 2.1]$ \\
Malayalam & 60.2 & 56.7 & 3.6 & $[1.0, 6.1]$ \\
Nepali & 55.0 & 52.7 & 2.3 & $[-0.3, 4.9]$ \\
Bengali & 67.2 & 65.9 & 1.3 & $[-1.1, 3.7]$ \\
Telugu & 61.8 & 61.2 & 0.6 & $[-1.1, 2.3]$ \\
Kannada & 63.0 & 62.6 & 0.4 & $[-1.2, 2.1]$ \\
Gujarati & 60.9 & 62.7 & $-1.8$ & $[-3.6, 0.0]$ \\
Assamese & 56.4 & 54.8 & 1.7 & $[-1.0, 4.3]$ \\
\midrule
Mean of 12 & 59.7 & 57.0 & 2.8 & $[2.0, 3.5]$ \\
\bottomrule
\end{tabular}
\end{table}

\textbf{More broken blocks, lower accuracy.}
We break 0, 25, 50, 75 or 100\% of the affected blocks in Thai, Hindi, Bengali and Tamil. Mean accuracy falls at each step (Table~\ref{tab:s-dose}), although not at every step within each language.

\textbf{Fragmentation against lost marks.}
The control adds the same number of extra tokens per item at random places, not before a mark (one seed; Appendix~\ref{sec:s-stats} gives the matching). Random cuts reproduce most of the mean loss, and the fault costs more on average but not in every language (Tables~\ref{tab:s-dose} and~\ref{tab:s-control}). Means here cover these four languages, not all 12.

\begin{table}[!t]
\centering
\caption{Qwen3.5-4B accuracy (percent) when a share of the affected blocks is broken (0\% is right ids, 100\% faulty ids), and with the same number of extra tokens as the faulty ids from random cuts. Mean accuracy falls at every step; the fitted loss from 0 to 100\% is 18.1 points $[16.0, 20.0]$. Random cuts alone cost accuracy in Thai, Bengali and Tamil.}
\label{tab:s-dose}
\footnotesize
\begin{tabular}{lrrrrrr}
\toprule
Language & 0\% & 25\% & 50\% & 75\% & 100\% & Random \\
\midrule
Thai & 74.4 & 70.3 & 66.9 & 62.7 & 58.3 & 50.7 \\
Hindi & 61.0 & 62.3 & 60.9 & 58.0 & 54.4 & 62.0 \\
Bengali & 67.9 & 63.0 & 59.7 & 54.1 & 50.6 & 56.6 \\
Tamil & 69.7 & 57.1 & 50.6 & 42.6 & 36.9 & 47.1 \\
\midrule
Mean of 4 & 68.2 & 63.2 & 59.5 & 54.4 & 50.0 & -- \\
\bottomrule
\end{tabular}
\end{table}

\begin{table}[!t]
\centering
\caption{Differences in accuracy (points, 95\% interval) behind Table~\ref{tab:s-dose}. A positive value in the last column means the fault costs more than random cuts: it does on average and in Hindi, Bengali and Tamil, and the reverse holds in Thai.}
\label{tab:s-control}
\footnotesize
\begin{tabular}{lll}
\toprule
Language & Right minus random & Random minus faulty \\
\midrule
Thai & $+23.7$ $[19.6, 28.0]$ & $-7.6$ $[-11.8, -3.3]$ \\
Hindi & $-1.0$ $[-4.6, 2.7]$ & $+7.6$ $[3.5, 11.5]$ \\
Bengali & $+11.3$ $[7.5, 15.2]$ & $+6.0$ $[1.8, 10.3]$ \\
Tamil & $+22.6$ $[18.1, 27.1]$ & $+10.3$ $[5.9, 14.6]$ \\
\midrule
Mean of 4 & $+14.1$ $[11.8, 16.5]$ & $+4.1$ $[1.7, 6.4]$ \\
\bottomrule
\end{tabular}
\end{table}

\textbf{Which languages can be touched.}
Ids change in 30 of the 122 Belebele languages (Table~\ref{tab:s-exposure}). Exposure says which languages are touched; it does not rank the heavily touched ones by loss.

\begin{table}[!t]
\centering
\caption{Exposure (extra tokens as a percentage of right tokens, Belebele passages) of the 30 of 122 languages whose ids change; 0.0 means below 0.05. The large values are all in South and Southeast Asian languages, and the other 92 languages, English included, have identical ids.}
\label{tab:s-exposure}
\footnotesize
\begin{tabular}{lr@{\hspace{14pt}}lr}
\toprule
Language & Exp. & Language & Exp. \\
\midrule
Thai & 77.3 & Khmer & 5.9 \\
Tamil & 51.6 & Punjabi & 4.5 \\
Hindi & 49.3 & Lao & 1.8 \\
Marathi & 42.8 & Arabic & 1.2 \\
Burmese & 42.7 & Najdi Arabic & 0.8 \\
Malayalam & 41.8 & Mesopotamian Arabic & 0.4 \\
Nepali & 39.2 & North Levantine Arabic & 0.2 \\
Bengali & 38.1 & Western Persian & 0.2 \\
Telugu & 33.6 & Moroccan Arabic & 0.1 \\
Kannada & 23.6 & Urdu & 0.1 \\
Gujarati & 17.0 & Egyptian Arabic & 0.0 \\
Assamese & 15.9 & Southern Pashto & 0.0 \\
Sinhala & 9.1 & Sindhi & 0.0 \\
Odia & 8.9 & Yoruba & 0.0 \\
Shan & 6.9 & Tibetan & 0.0 \\
\bottomrule
\end{tabular}
\end{table}

\section{Ranking Details}\label{sec:s-rank}

\textbf{Mean over 12 languages.}
Faulty ids move Qwen3.5-4B from first to third of seven models on the 12-language mean (Table~\ref{tab:s-pairs}). We added this test after seeing the data, and the 12 languages were chosen for high exposure.

\textbf{Single languages.}
Ten of 180 comparisons reverse with both arms resolved, all of them involving Qwen3.5-4B (Table~\ref{tab:s-reversals}). A further 58 leads are resolved in one arm only, and 5 plain changes of order are not resolved. The 180 comparisons are not independent. Table~\ref{tab:s-acc7} gives the accuracies behind them.

\begin{table*}[!t]
\centering
\caption{Difference in 12-language mean accuracy (first minus second model, points) with simultaneous 95\% max-$t$ intervals, for every pair with a Qwen3.5 model. Qwen3.5-4B leads Qwen3-4B and Gemma 3 4B with right ids and trails both with faulty ids. This test on the mean was added after seeing the data.}
\label{tab:s-pairs}
\footnotesize
\begin{tabular}{llrr}
\toprule
First & Second & Right ids & Faulty ids \\
\midrule
Qwen3.5-4B & Qwen3.5-2B & $+19.1$ $[15.2, 23.1]$ & $+15.9$ $[11.7, 20.1]$ \\
Qwen3.5-4B & Qwen3.5-0.8B & $+35.8$ $[30.8, 40.7]$ & $+22.1$ $[17.0, 27.1]$ \\
Qwen3.5-4B & Qwen3-4B & $+4.9$ $[2.2, 7.6]$ & $-13.2$ $[-16.2, -10.2]$ \\
Qwen3.5-4B & Qwen3-1.7B & $+35.2$ $[30.2, 40.3]$ & $+17.1$ $[12.4, 21.8]$ \\
Qwen3.5-4B & Gemma 3 4B & $+9.8$ $[6.2, 13.4]$ & $-8.3$ $[-11.7, -4.9]$ \\
Qwen3.5-4B & Gemma 4 E2B & $+19.0$ $[15.4, 22.6]$ & $+0.9$ $[-2.3, 4.1]$ \\
\midrule
Qwen3.5-2B & Qwen3.5-0.8B & $+16.6$ $[13.3, 20.0]$ & $+6.2$ $[3.8, 8.5]$ \\
Qwen3.5-2B & Qwen3-4B & $-14.2$ $[-17.6, -10.9]$ & $-29.1$ $[-33.4, -24.8]$ \\
Qwen3.5-2B & Qwen3-1.7B & $+16.1$ $[12.7, 19.5]$ & $+1.2$ $[-1.1, 3.5]$ \\
Qwen3.5-2B & Gemma 3 4B & $-9.3$ $[-12.1, -6.6]$ & $-24.2$ $[-27.7, -20.7]$ \\
Qwen3.5-2B & Gemma 4 E2B & $-0.2$ $[-3.0, 2.7]$ & $-15.0$ $[-18.4, -11.6]$ \\
\midrule
Qwen3.5-0.8B & Qwen3-4B & $-30.9$ $[-35.3, -26.4]$ & $-35.3$ $[-40.3, -30.3]$ \\
Qwen3.5-0.8B & Qwen3-1.7B & $-0.6$ $[-2.5, 1.4]$ & $-5.0$ $[-6.9, -3.0]$ \\
Qwen3.5-0.8B & Gemma 3 4B & $-26.0$ $[-29.7, -22.3]$ & $-30.4$ $[-34.5, -26.3]$ \\
Qwen3.5-0.8B & Gemma 4 E2B & $-16.8$ $[-20.6, -13.0]$ & $-21.2$ $[-25.5, -16.9]$ \\
\bottomrule
\end{tabular}
\end{table*}

\begin{table*}[!t]
\centering
\caption{Accuracy (percent) of the seven models per language; R is right ids, F is faulty ids. The ids of the four models on the right do not change, so every change of order comes from the Qwen3.5 columns.}
\label{tab:s-acc7}
\footnotesize
\begin{tabular}{lrrrrrrrrrr}
\toprule
 & \multicolumn{2}{c}{Qwen3.5-4B} & \multicolumn{2}{c}{Qwen3.5-2B} & \multicolumn{2}{c}{Qwen3.5-0.8B} & Qwen3-4B & Qwen3-1.7B & Gemma 3 4B & Gemma 4 E2B \\
\cmidrule(lr){2-3}\cmidrule(lr){4-5}\cmidrule(lr){6-7}
Language & R & F & R & F & R & F & & & & \\
\midrule
Thai & 74.4 & 58.3 & 58.0 & 35.6 & 39.7 & 26.1 & 71.7 & 41.0 & 60.6 & 51.3 \\
Tamil & 69.7 & 36.9 & 45.9 & 26.4 & 28.9 & 23.7 & 60.4 & 27.4 & 59.4 & 41.7 \\
Hindi & 61.0 & 54.4 & 46.1 & 32.9 & 31.0 & 23.9 & 64.1 & 34.3 & 59.6 & 48.9 \\
Marathi & 62.4 & 44.1 & 46.4 & 30.6 & 25.0 & 23.6 & 63.9 & 27.9 & 57.7 & 46.9 \\
Burmese & 59.1 & 34.7 & 43.3 & 28.0 & 25.6 & 22.6 & 51.4 & 25.6 & 46.6 & 49.6 \\
Malayalam & 69.6 & 45.0 & 44.3 & 29.6 & 26.7 & 23.7 & 62.3 & 28.0 & 55.3 & 48.7 \\
Nepali & 59.4 & 45.4 & 43.4 & 31.7 & 26.1 & 23.9 & 56.4 & 28.7 & 55.7 & 43.0 \\
Bengali & 67.9 & 50.6 & 48.6 & 29.3 & 34.1 & 24.9 & 61.6 & 28.3 & 55.7 & 42.3 \\
Telugu & 64.7 & 39.6 & 43.7 & 26.1 & 25.3 & 23.6 & 54.7 & 27.9 & 54.1 & 41.0 \\
Kannada & 64.0 & 46.0 & 43.0 & 30.1 & 28.4 & 25.7 & 55.9 & 27.4 & 52.7 & 43.7 \\
Gujarati & 61.9 & 49.3 & 38.3 & 30.7 & 24.0 & 24.1 & 59.9 & 29.0 & 52.7 & 46.6 \\
Assamese & 59.3 & 51.9 & 42.7 & 34.3 & 29.1 & 25.4 & 52.3 & 25.3 & 45.6 & 42.0 \\
\midrule
Mean of 12 & 64.5 & 46.3 & 45.3 & 30.4 & 28.7 & 24.3 & 59.5 & 29.2 & 54.6 & 45.5 \\
\bottomrule
\end{tabular}
\end{table*}

\begin{table}[!t]
\centering
\caption{The 10 full reversals among 180 comparisons: Qwen3.5-4B minus the named model (points, simultaneous 95\% max-$t$ intervals). Each lead with right ids turns into a resolved deficit with faulty ids.}
\label{tab:s-reversals}
\scriptsize
\setlength{\tabcolsep}{2pt}
\begin{tabular}{llll}
\toprule
Against & Language & Right ids & Faulty ids \\
\midrule
Qwen3-4B & Tamil & $+9.3$ $[2.4, 16.1]$ & $-23.6$ $[-32.0, -15.2]$ \\
Qwen3-4B & Burmese & $+7.7$ $[0.4, 15.0]$ & $-16.7$ $[-24.9, -8.6]$ \\
Qwen3-4B & Malayalam & $+7.3$ $[0.3, 14.3]$ & $-17.3$ $[-25.3, -9.3]$ \\
Qwen3-4B & Telugu & $+10.0$ $[2.8, 17.2]$ & $-15.1$ $[-23.4, -6.9]$ \\
Qwen3-4B & Kannada & $+8.1$ $[0.7, 15.6]$ & $-9.9$ $[-17.0, -2.7]$ \\
Gemma 3 4B & Tamil & $+10.3$ $[2.4, 18.2]$ & $-22.6$ $[-31.1, -14.1]$ \\
Gemma 3 4B & Burmese & $+12.6$ $[5.0, 20.1]$ & $-11.9$ $[-19.9, -3.9]$ \\
Gemma 3 4B & Malayalam & $+14.3$ $[6.4, 22.1]$ & $-10.3$ $[-18.4, -2.2]$ \\
Gemma 3 4B & Telugu & $+10.6$ $[2.9, 18.3]$ & $-14.6$ $[-22.8, -6.3]$ \\
Gemma 4 E2B & Burmese & $+9.6$ $[1.9, 17.2]$ & $-14.9$ $[-23.2, -6.5]$ \\
\bottomrule
\end{tabular}
\end{table}

\section{Census and Other Models}\label{sec:s-census}

\textbf{How the census was made.}
We took popular models, older ones and ones from the 5.x series, and compared the ids each gets from its own release with the ids from release 5.27.1, the current one when we ran it. Weights play no part: the census compares ids only. It uses a few short test strings, so it can miss changed models.

\textbf{What it counts.}
Ids change only outside English for 28 older and 93 5.x models, and on English for 80 and 6 (Table~\ref{tab:s-census}). A changed id sequence does not show that a task score drops, and these counts are not a prevalence estimate.

\begin{table}[!t]
\centering
\caption{Census of 2,834 models, each compared with its own release: number of models whose ids change. Among 5.x models most changes fall outside English only, many in copies of Qwen3.5; a changed model is not necessarily damaged.}
\label{tab:s-census}
\footnotesize
\begin{tabular}{lrrr}
\toprule
 & & \multicolumn{2}{c}{Ids change} \\
\cmidrule(lr){3-4}
Group & Models & Not on English & On English \\
\midrule
Popular older models & 2,250 & 28 & 80 \\
Popular 5.x models & 584 & 93 & 6 \\
\bottomrule
\end{tabular}
\end{table}

\textbf{The cause of the Qwen fault.}
One branch in release 5.6.0 causes the fault. The checkpoints declare the class \texttt{Qwen2Tokenizer}, and this branch uses the declared class instead of the model's own \texttt{tokenizer.json}. We loaded four models in 5.5.4, in 5.6.0, and in 5.6.0 with only that branch turned off, and compared the ids with those of the model's own file. The ids are wrong in Tamil, Thai and Hindi only while the branch is active (Table~\ref{tab:s-cause}). Qwen3.8-2.4T-A95B is already wrong in 5.3.0 and 5.4.0, so this account covers the models we scored and not every Qwen model type.

\begin{table}[!t]
\centering
\caption{Passages, of 488 per language, whose ids equal those of the model's own \texttt{tokenizer.json}. One branch in 5.6.0 accounts for the whole fault. Every row holds for each of Qwen3.5-0.8B, 2B, 4B and Qwen3.8-27B.}
\label{tab:s-cause}
\footnotesize
\begin{tabular}{lrrrr}
\toprule
Release & English & Tamil & Thai & Hindi \\
\midrule
5.5.4 & 488 & 488 & 488 & 488 \\
5.6.0 & 488 & 0 & 0 & 0 \\
5.6.0, branch off & 488 & 488 & 488 & 488 \\
\bottomrule
\end{tabular}
\end{table}

\textbf{Related changes in other families.}
Other model families lost their ids to other code changes. We reverted three such changes one at a time, in 5.3.0, 5.6.0 and 5.20.2, and compared the ids with those of an earlier release (5.2.0, 5.5.0 and 5.16.1). The earlier ids came back for 11 of 11, 37 of 37 and 4 of 4 affected models. Among 150 control models per change, 0, 2 and 0 changed. These reverts say nothing about the Qwen fault.

\textbf{The cause in Granite and OLMo~3.} Both files hold a splitting rule that attaches a character such as a combining mark to the letters after it. The faulty releases use the rule of GPT-2, which leaves such a character alone. We put the GPT-2 rule into each model's own \texttt{tokenizer.json} and compared the result with the faulty ids. They agree on 900 of 900 questions in English and the 12 high-exposure languages for Granite, and in all 22 languages scored for OLMo~3. The unmodified files give the right ids on the same questions.

\textbf{Tools that pinned a faulty release.}
Three tools shipped versions that pinned or capped a faulty release: vLLM 0.31.0, where every allowed release is faulty; SGLang 0.5.11, 0.5.13 and 0.5.15; and Axolotl 0.17.0 to 0.20.0. We read this in their dependency metadata and did not run them end to end. SGLang 0.5.15 has its own repair function. We ran that function, unmodified, on Qwen3.5-9B under Transformers 5.9.0 and 5.16.1, not under 5.12.1, the release SGLang pins. It changes nothing: a Thai sentence stays at 14 tokens where 7 are right, and a Hindi one at 19 where 11 are right. The function compares only the type of the splitter, and that type is the same in both cases.

\section{The Published Comparison in Detail}\label{sec:s-published}

\textbf{What was published.} \citet{du2026lost} compare 25 tuned decision models and three untuned bases on 17 tasks in 14 languages. For the untuned bases they report a Tamil loss from English of 3.9 points for Gemma~4, 21.4 for Qwen3.8, and 16.3 for Qwen3.5, and they read the difference as coming from pre-training. Their appendix states the software versions of the runs: the untuned bases and most tuned models used Transformers 5.17.0 with bf16 weights. That disclosure made the check below possible.

\textbf{Setup of our re-test.} We ran untuned Qwen3.8-27B (revision 37561816e66b) and gemma-4-31B-it (revision 842da3794eaa) in bf16. XCOPA and SIB-200 use the authors' system and user frame with our question wording; Belebele uses our own prompt (Appendix~\ref{sec:s-prompts}). Qwen has two arms, right ids (release 4.57.6) and faulty ids (release 5.17.0). Gemma's ids are the same in release 5.17.0 and in 5.27.1, the current release at the time of testing. We fixed the rules before any score: the extra Tamil loss of Qwen over Gemma had to shrink by at least 25\% with right ids, with a 95\% interval above zero.

\textbf{Change of primary task.} XCOPA replaced SIB-200 as the primary task before any score existed; Appendix~\ref{sec:s-protocol} gives the reason.

\textbf{Results.} Right ids remove most of the extra Tamil loss on XCOPA and leave a real gap on Belebele (Table~\ref{tab:s-published}). On XCOPA the faulty-arm result is not a preference for one option letter: the AUROC between items with key A and key B falls from .98 with right ids to .64 with faulty ids.

\begin{table*}[t]
\centering
\caption{Right ids remove most of Qwen's extra Tamil loss over Gemma on XCOPA and SIB-200, but an extra loss remains on Belebele. Entries are percent correct or differences in points, with paired 95\% bootstrap intervals (over passages for Belebele, over items otherwise). Tamil loss is English minus Tamil; extra Tamil loss is the Qwen loss minus the Gemma loss; shrinkage is one minus the ratio of extra loss with right ids to that with faulty ids.}
\label{tab:s-published}
\begin{tabular}{@{}lccc@{}}
\toprule
Quantity & XCOPA (500), primary & SIB-200 (1,004) & Belebele (900) \\
\midrule
Qwen, English & 99.6 $[99.0, 100.0]$ & 87.5 $[85.5, 89.5]$ & 96.0 $[94.6, 97.2]$ \\
Qwen, Tamil, right ids & 92.6 $[90.2, 94.8]$ & 86.2 $[84.0, 88.2]$ & 77.7 $[74.9, 80.4]$ \\
Qwen, Tamil, faulty ids & 61.0 $[56.6, 65.2]$ & 78.1 $[75.5, 80.6]$ & 53.0 $[49.6, 56.4]$ \\
Gemma, English & 99.8 $[99.4, 100.0]$ & 88.2 $[86.3, 90.2]$ & 96.7 $[95.5, 97.8]$ \\
Gemma, Tamil & 95.0 $[93.0, 96.8]$ & 88.0 $[86.0, 90.0]$ & 86.4 $[84.0, 88.7]$ \\
\midrule
Qwen Tamil loss, right ids & 7.0 $[4.8, 9.4]$ & 1.4 $[-0.4, 3.2]$ & 18.3 $[15.7, 21.1]$ \\
Qwen Tamil loss, faulty ids & 38.6 $[34.2, 43.0]$ & 9.5 $[7.0, 12.0]$ & 43.0 $[39.4, 46.7]$ \\
Gemma Tamil loss & 4.8 $[3.0, 6.8]$ & 0.2 $[-1.3, 1.7]$ & 10.2 $[8.1, 12.5]$ \\
\midrule
Extra Tamil loss, right ids & 2.2 $[-0.2, 4.8]$ & 1.2 $[-0.7, 3.1]$ & 8.1 $[5.3, 10.9]$ \\
Extra Tamil loss, faulty ids & 33.8 $[29.2, 38.6]$ & 9.3 $[6.7, 11.9]$ & 32.8 $[28.9, 36.6]$ \\
Faulty minus right & 31.6 $[27.0, 36.2]$ & 8.1 $[6.0, 10.2]$ & 24.7 $[21.3, 28.1]$ \\
Shrinkage (\%) & 93.5 $[86.2, 100.7]$ & 87.1 $[69.8, 109.1]$ & 75.3 $[67.8, 83.1]$ \\
\bottomrule
\end{tabular}
\end{table*}

\textbf{Belebele in other languages.} The large effect at 27B is in Tamil. The Tamil gap to English is 43.0 points $[39.4, 46.7]$ with faulty ids and 18.3 $[15.7, 21.1]$ with right ids, so the release accounts for 57\% $[51.6, 62.9]$ of the gap seen with faulty ids. A gap of about 18 points remains. Thai falls from 84.9 to 81.8, a loss of 3.1 $[1.2, 4.9]$. Hindi falls from 78.7 to 77.0, and this loss of 1.7 $[-0.4, 3.7]$ is not resolved. Swahili, with identical ids in both releases, scores 85.6.

\textbf{The published Qwen models.} We checked the ids that ten published Qwen-based models in the comparison receive in release 5.17.0. All eight built on Qwen3.8 get wrong ids on all 200 Tamil passages tried, and their reported Tamil losses are 13.6 to 17.8 points. Both built on Qwen3.5 get right ids, and their reported losses are 4.3 and 4.8. This pattern does not isolate the release: ids and base family change together, and tuning differs between models.

\textbf{What we do not reproduce or explain.} Our re-test supports the direction of the problem, not the size of any published number. First, we scored untuned models, while the paper's main results are for tuned ones. Second, our question wording and scoring code differ from theirs. Third, our Tamil loss on XCOPA with faulty ids, 38.6 points, looks larger than the authors' average XCOPA loss over models and languages leaves room for. Their paper does not print Tamil XCOPA per model, and we could not tell whether Tamil is among the languages in that average. The 57\% above is a share of a Belebele gap and does not transfer to their 21.4. We have not contacted the authors.

\textbf{Literature audit.} We searched cs.CL papers dated 22 April to 25 December 2026 whose abstract names an affected language. Of 1,737, the text of 1,671 could be searched. Of these, 248 name a Qwen3.5 to Qwen3.9 model, and at most 20 of those state a Transformers or vLLM version. The search matches patterns and was not checked by hand. It does not show whether a paper's inputs were affected; we confirm one case, the comparison above.

\section{Tests That Failed}\label{sec:s-failed}

Three tests of wider claims failed under rules fixed before their results. We also report a secondary test and a scan that bound how far the fault reaches.

\textbf{Harm in the current release that English does not show.} We asked whether models outside Qwen3.5 lose accuracy in release 5.27.1, against their own release, on a language whose ids change. The frame was every parent model with such a change in our census, after removing the Qwen3.5 family; only eight parents remained. A parent counted as damaged if it lost at least 2 points with a paired 95\% interval above zero, and the test needed three. None was damaged (Table~\ref{tab:s-parents}). Three parents were not run because their natural inputs do not change, and one could not be scored; all four count as not damaged.

\begin{table*}[t]
\centering
\caption{None of the eight remaining parents meets the damage rule in release 5.27.1, even where every input changes. Loss is own release minus 5.27.1 in points, with paired 95\% intervals where scored.}
\label{tab:s-parents}
\footnotesize\setlength{\tabcolsep}{4pt}
\begin{tabular}{@{}llccl@{}}
\toprule
Parent & Task and metric & Own release & 5.27.1 & Loss and outcome \\
\midrule
EXAONE-3.5-2.4B & Belebele Chinese (900 of 900 change) & 71.8 & 72.1 & $-0.3$ $[-1.7, 1.0]$, not damaged \\
 & Belebele Korean (12 of 900 change) & 74.0 & 74.0 & 0.0, not damaged \\
ruT5 summarizer & Gazeta ROUGE-L, 1,000 articles & 20.6 & 20.0 & 0.6 $[0.3, 0.8]$, below 2 points \\
rinna GPT-NeoX small & Japanese next-token accuracy & 34.3 & 34.3 & 0.0, not damaged \\
Yi & Belebele En + Zh (earlier run) & -- & -- & 0.0 $[-0.7, 0.7]$, not damaged \\
OpenMed PII (Portuguese) & Portuguese (0 of 488 change) & -- & -- & not run: inputs identical \\
Qwen3-ASR & speech; default prompt ids unchanged & -- & -- & not run: inputs identical \\
Audio8-ASR & speech; default prompt ids unchanged & -- & -- & not run: inputs identical \\
syr\_model\_bert & Chinese masked word; no prediction head & -- & -- & not scorable \\
\bottomrule
\end{tabular}
\end{table*}

The ruT5 summarizer shows a smaller effect that is real. On the changed articles alone it loses 3.0 points $[1.8, 4.2]$, but the rule was defined on all articles. The speech models were not tested with user-written context in an affected language, which would change their ids. In the Qwen3.5 family itself, 104 of 108 descendant models get right ids in the current release.

\textbf{A secondary real-text frame.} The census used short strings, which can miss changes. We therefore also selected models whose English ids are identical on all English passages and whose ids change in a language named on the model card. Only two parents qualified, too few to estimate any share. A Persian BERT model (bert-fa-zwnj-base) is damaged: masked-word accuracy falls from 55.1 to 48.5, a loss of 6.6 $[5.1, 8.0]$. The current release drops its zero-width non-joiner token; words within three tokens of one lose 18.5 $[14.8, 22.2]$, and other words 0.7 $[-0.3, 1.7]$. The translation model MADLAD-400-3B, scored by chrF into English over 488 passages, is not damaged. The decision language, Maltese, loses $-0.1$ $[-0.3, 0.2]$. Basque and Xhosa change by less than 0.1. Korean loses 0.4 $[0.2, 0.7]$ overall and 5.2 $[2.7, 8.0]$ on its 38 changed passages.

\textbf{A check in many scripts.} We tested whether one sentence per writing system finds changed models better than English sentences. On 56 parents (90 changed models) not used while developing the check, it found 73.2\%. The same number of English sentences found 53.6\%, and all available English text also found 73.2\%. The rule required 95\% detection and a lead of 20 points over the equal-sized English check; the lead was 19.6 points. The multi-script check raised no flag on 2,589 unchanged models (all parents).

\textbf{A fix that trusts the model's tokenizer file.} We patched the library to follow the model's own \texttt{tokenizer.json}, and required it to give right ids for at least 98\% of each group of unseen models. On the first set it reached 97.6\% (581 of 595). We corrected one cause and tried once more on a second set of unseen models, where it reached 97.4\% (482 of 495), against 93.7\% without the patch. Both missed. The patch also turned some previously right models wrong: three on the first set and one on the second. We know two cases where following the file is incorrect, both found by the library's tests and outside our census of text models. Whisper adds language marks when the caller passes a language argument, which the patch drops. Siglip2 lowercases text on purpose, although its model file does not.

\textbf{Releases between a model's own and the current one.} A fault can appear and be repaired between releases. We encoded nine short sentences with 166 models from well-known publishers in eight releases. We saw no change for Gemma, Mistral, Phi, GLM, gpt-oss, Falcon, LFM, or Command models. Some families also changed English ids and could not count under our rule, which required identical English ids. MiniMax-M1 gets wrong Hindi, Tamil, and Bengali ids from release 5.3.0 through 5.27.1, and M2 and M2.5 only in 5.3.0; these models were too large for us to score. Granite-4.1-3b changes in releases 5.0.0 to 5.4.0; Table~\ref{tab:s-granite} gives its scores, and its changed English ids fail the rule.

This scan has clear limits. Nine short sentences can miss a change: they showed none in Granite's English, yet all 900 real questions change. Kimi and Grok models were not tested. A declared version does not settle which ids are right: for Qwen3.8-Flash-Next the release it declares as its own was itself wrong, so a change of ids since then is a repair.

\textbf{A wider scan of the same kind.} We then compared 1,241 distinct tokenizers of text generators in seven releases (4.57.6 to 5.20.2), with 40 English Belebele passages and three in each of 30 other languages. The Qwen3.5 type and Granite were left out as known. A new family would count if its English ids were identical on all 900 questions and it lost at least 2 points on average elsewhere, with an interval above zero. In 71 groups the ids change in some release. Of the text generators among them we scored four, chosen before any score: SmolLM2-1.7B~\cite{smollm2}, EXAONE-3.5-2.4B, and OLMo~2~\cite{olmo2} and OLMo~3. DeepSeek was scored under a separate, descriptive rule. Table~\ref{tab:s-olmo-deepseek} gives OLMo~3 and DeepSeek, and Table~\ref{tab:s-nochange} the languages and models without a loss. No family met the rule: OLMo~3 loses points but its English ids change, and EXAONE and SmolLM2 show no harm. OLMo-2-1B scores near chance outside English even with right ids, so it cannot show harm (mean change of 21 languages $-0.6$ $[-1.9, 0.6]$). We did not score Vicuna (Korean ids change), whose weights exist only in an unsafe file format, or models too large for our GPU, such as ERNIE-4.5-21B and MiniMax-M2. The scan therefore gives no rate.

\textbf{Notes on the DeepSeek run.} The chat template opens a thinking block. We close it at once and read the answer letter next, with the same closing tokens in both arms. A first English score, made with closing tokens that the faulty release had itself altered, was discarded as an artifact of our setup and rerun. The model ran in 4-bit; a planned check in bf16 was not done.

\begin{table*}[!t]
\centering
\caption{OLMo-3-7B-Instruct (ids of 4.57.6 against 5.0.0, 8-bit weights) and DeepSeek-R1-Distill-Llama-8B (4.57.6 against 5.16.1, 4-bit weights) on all 900 Belebele questions: accuracy (percent) and loss (points, 95\% interval). OLMo~3 keeps its English score and loses in five of 12 languages; DeepSeek also loses in English, and its faulty scores outside English are at chance level (25).}
\label{tab:s-olmo-deepseek}
\footnotesize
\begin{tabular}{lrrrlrrrl}
\toprule
 & \multicolumn{4}{c}{OLMo 3 7B} & \multicolumn{4}{c}{DeepSeek-R1-Distill 8B} \\
\cmidrule(lr){2-5}\cmidrule(lr){6-9}
Language & Right & Faulty & Loss & Interval & Right & Faulty & Loss & Interval \\
\midrule
English & 86.7 & 87.0 & $-0.3$ & $[-1.6, 0.9]$ & 65.7 & 40.6 & 25.1 & $[21.5, 28.7]$ \\
\midrule
Thai & 51.4 & 46.4 & 5.0 & $[2.0, 8.1]$ & 49.7 & 23.7 & 26.0 & $[21.6, 30.2]$ \\
Tamil & 45.0 & 34.9 & 10.1 & $[6.9, 13.4]$ & 34.6 & 23.0 & 11.6 & $[7.0, 16.1]$ \\
Hindi & 45.7 & 42.1 & 3.6 & $[0.6, 6.6]$ & 40.6 & 23.1 & 17.4 & $[13.7, 21.1]$ \\
Marathi & 44.0 & 39.6 & 4.4 & $[1.2, 7.6]$ & 36.2 & 23.3 & 12.9 & $[9.2, 16.6]$ \\
Burmese & 30.0 & 29.6 & 0.4 & $[-2.0, 2.9]$ & 26.4 & 24.0 & 2.4 & $[-2.0, 6.8]$ \\
Malayalam & 41.3 & 40.1 & 1.2 & $[-1.7, 4.2]$ & 31.6 & 23.2 & 8.3 & $[3.9, 12.8]$ \\
Nepali & 41.4 & 41.0 & 0.4 & $[-2.8, 3.7]$ & 32.4 & 22.7 & 9.8 & $[6.1, 13.4]$ \\
Bengali & 46.4 & 43.0 & 3.4 & $[0.4, 6.4]$ & 34.1 & 23.8 & 10.3 & $[6.4, 14.2]$ \\
Telugu & 41.1 & 41.1 & 0.0 & $[-2.2, 2.2]$ & 29.7 & 23.1 & 6.6 & $[2.5, 10.7]$ \\
Kannada & 38.6 & 39.0 & $-0.4$ & $[-2.8, 1.8]$ & 33.0 & 23.1 & 9.9 & $[5.6, 14.1]$ \\
Gujarati & 41.0 & 41.6 & $-0.6$ & $[-2.8, 1.6]$ & 30.4 & 23.7 & 6.8 & $[3.1, 10.5]$ \\
Assamese & 37.1 & 36.6 & 0.6 & $[-2.4, 3.5]$ & 29.4 & 23.1 & 6.3 & $[2.6, 10.0]$ \\
\midrule
Mean of 12 & 41.9 & 39.6 & 2.4 & $[1.3, 3.3]$ & 34.0 & 23.3 & 10.7 & $[7.7, 13.7]$ \\
\bottomrule
\end{tabular}
\end{table*}

\begin{table}[!t]
\centering
\caption{Changed ids that do not lower the mean score: Belebele accuracy (percent), loss (points, 95\% interval), and the number of the 900 inputs whose ids change (Ch.). The EXAONE mean covers the six languages in which at least half of the inputs change. SmolLM2 is close to chance (25) outside English, so it says little.}
\label{tab:s-nochange}
\footnotesize
\setlength{\tabcolsep}{3.5pt}
\begin{tabular}{lrrrrl}
\toprule
Language & Ch. & Right & Faulty & Loss & Interval \\
\midrule
\multicolumn{6}{l}{\emph{EXAONE-3.5-2.4B, ids of 5.3.0}} \\
English & 5 & 88.1 & 88.1 & 0.0 & $[0.0, 0.0]$ \\
Chinese & 900 & 76.4 & 77.2 & $-0.8$ & $[-2.1, 0.6]$ \\
Japanese & 319 & 72.3 & 73.3 & $-1.0$ & $[-1.8, -0.3]$ \\
Thai & 845 & 49.3 & 49.6 & $-0.2$ & $[-1.3, 0.8]$ \\
Bengali & 892 & 41.9 & 40.8 & 1.1 & $[-0.9, 3.1]$ \\
Burmese & 534 & 31.1 & 32.0 & $-0.9$ & $[-1.7, -0.2]$ \\
Lao & 884 & 34.7 & 33.9 & 0.8 & $[-0.8, 2.3]$ \\
Armenian & 871 & 35.4 & 36.2 & $-0.8$ & $[-2.4, 0.9]$ \\
Khmer & 43 & 34.2 & 34.1 & 0.1 & $[0.0, 0.3]$ \\
Urdu & 26 & 42.9 & 42.9 & 0.0 & $[0.0, 0.0]$ \\
Korean & 12 & 80.1 & 80.1 & 0.0 & $[0.0, 0.0]$ \\
Mean of 6 & & 44.8 & 44.9 & $-0.1$ & $[-0.7, 0.5]$ \\
\midrule
\multicolumn{6}{l}{\emph{SmolLM2-1.7B, ids of 5.16.1}} \\
English & 1 & 52.2 & 52.2 & 0.0 & $[0.0, 0.0]$ \\
Tamil & 16 & 30.0 & 29.9 & 0.1 & $[0.0, 0.3]$ \\
Burmese & 403 & 25.9 & 26.1 & $-0.2$ & $[-1.2, 0.8]$ \\
Khmer & 36 & 26.4 & 26.4 & 0.0 & $[-0.3, 0.3]$ \\
\midrule
\multicolumn{6}{l}{\emph{OLMo-3-7B, nine further languages}} \\
Russian & 900 & 70.0 & 72.2 & $-2.2$ & $[-4.4, 0.1]$ \\
Hebrew & 900 & 43.0 & 44.9 & $-1.9$ & $[-4.0, 0.2]$ \\
Persian & 900 & 53.9 & 53.8 & 0.1 & $[-1.9, 2.2]$ \\
Arabic & 900 & 60.8 & 60.1 & 0.7 & $[-1.4, 2.8]$ \\
Japanese & 900 & 58.7 & 62.2 & $-3.6$ & $[-5.9, -1.3]$ \\
Chinese & 900 & 74.7 & 77.7 & $-3.0$ & $[-4.9, -1.1]$ \\
Korean & 900 & 62.0 & 63.0 & $-1.0$ & $[-3.1, 1.1]$ \\
French & 900 & 74.7 & 76.8 & $-2.1$ & $[-4.1, -0.1]$ \\
German & 900 & 72.0 & 72.1 & $-0.1$ & $[-2.3, 1.9]$ \\
Mean of 9 & & 63.3 & 64.8 & $-1.5$ & $[-2.3, -0.6]$ \\
\bottomrule
\end{tabular}
\end{table}

\section{Reproducibility Record}\label{sec:s-repro}

Repeating the main result takes two releases of one library, the model and data files, and a single 16\,GB GPU.

\textbf{Releases compared.} All releases are of Hugging Face Transformers~\cite{transformers}. Right ids come from 4.57.6. The other arm is 5.16.1 for the cost, cause and ranking experiments (Qwen3.5), 5.17.0 for the Tamil gap and the published contrast (Qwen3.8), 5.4.0 for Granite-4.1-3b, 5.0.0 for OLMo~3, 5.9.0 for OLMo~2, 5.3.0 for the between-release run of EXAONE, 5.16.1 for DeepSeek and SmolLM2, and 5.27.1 for the models of Table~\ref{tab:parents}. OLMo~3 gets the same faulty ids in 5.2.0 and right ones in 5.3.0. The 11 faulty releases we checked are 5.6.0, 5.7.0, 5.8.0, 5.8.1, 5.9.0, 5.10.4, 5.12.1, 5.14.1, 5.15.0, 5.16.1 and 5.17.0. For Qwen3.5, the ids of 4.57.6 equal those of 5.27.1 on all Belebele prompts.

\begin{table}[t]
\caption{Revisions recorded with our runs. A rerun should pin these rather than the latest files.}
\label{tab:s-revisions}
\centering\footnotesize
\begin{tabular}{@{}ll@{}}
\toprule
Item & Revision \\
\midrule
Qwen/Qwen3.8-27B & \texttt{37561816e66b} \\
google/gemma-4-31B-it & \texttt{842da3794eaa} \\
intfloat/e5-mistral-7b-instruct & \texttt{d62cc4417be0} \\
Qdrant, multilingual MiniLM (ONNX) & \texttt{faf4aa422582} \\
rippertnt, HyperCLOVAX 1.5B (GGUF) & \texttt{3d2edd543d75} \\
minishlab/potion-base-8M & \texttt{bf8b056651a2} \\
Qwen/Qwen3.5-0.8B & \texttt{2fc06364715b} \\
Qwen/Qwen3.5-2B & \texttt{15852e8c1636} \\
Qwen/Qwen3.5-4B & \texttt{851bf6e806ef} \\
Qwen/Qwen3-1.7B & \texttt{70d244cc86cc} \\
Qwen/Qwen3-4B & \texttt{1cfa9a720891} \\
unsloth/gemma-3-4b-it & \texttt{bf46152c47f5} \\
google/gemma-4-E2B-it & \texttt{4adf15748de9} \\
ibm-granite/granite-4.1-3b & \texttt{c0650403e44e} \\
allenai/Olmo-3-7B-Instruct & \texttt{6e5971d9eba4} \\
allenai/OLMo-2-0425-1B-Instruct & \texttt{48d788eca847} \\
deepseek-ai/DeepSeek-R1-Distill-Llama-8B & \texttt{6a6f4aa41979} \\
LGAI-EXAONE/EXAONE-3.5-2.4B-Instruct & \texttt{ccce25bd39c1} \\
HuggingFaceTB/SmolLM2-1.7B-Instruct & \texttt{31b70e2e869a} \\
HooshvareLab/bert-fa-zwnj-base & \texttt{3880fac085e1} \\
google/madlad400-3b-mt & \texttt{fa184c675da0} \\
01-ai/Yi-6B-Chat & \texttt{2dbf63b0cb7b} \\
skt/A.X-4.0-Light & \texttt{ba21c20ea1b3} \\
jinaai/jina-reranker-v1-turbo-en & \texttt{b8c14f4e723d} \\
radlab/polish-cross-encoder & \texttt{7c2c5b9d023e} \\
w11wo, Indonesian RoBERTa sentiment & \texttt{ac452dcb0f49} \\
Decision Index code (commit) & \texttt{f8552a13b643} \\
PhilipMay/stsb\_multi\_mt (data) & \texttt{3acaa3dd} \\
openai/gsm8k (data) & \texttt{740312ad} \\
mteb/scifact (data) & \texttt{cf10ab68} \\
facebook/belebele (data) & \texttt{c8e56b6fb6e5} \\
\bottomrule
\end{tabular}
\end{table}

The revisions of the scored Qwen3.5, Qwen3, Gemma, Granite, OLMo, DeepSeek, EXAONE and SmolLM2 models, and of the last group of models and Belebele, were read from the Hub after the runs; none of these repositories changed between our downloads and that reading.

\textbf{Precision.} Qwen3.5, the rival models, Qwen3.8-27B, gemma-4-31B-it, Granite and EXAONE run in bf16. e5-mistral-7b-instruct runs in 4-bit (nf4) and A.X-4.0-Light in 4-bit. OLMo~3 runs in 8-bit, OLMo~2, EXAONE and SmolLM2 in bf16, and DeepSeek-R1-Distill in 4-bit (nf4). HyperCLOVAX is a GGUF file loaded in Transformers. Both arms of a comparison always use the same precision.

\textbf{Hardware.} All runs use one GPU with 16\,GB of memory. The 27B and 31B models do not fit at once, so we run them layer by layer. The model environment at the end of the study held Python 3.10.9, PyTorch 2.11.0 (CUDA 12.8), Transformers 5.20.2 and bitsandbytes 0.51.0, with GPU driver 610.88.

\textbf{To repeat a comparison.}
\begin{enumerate}
\item Install the two releases in separate environments. Check the version that is actually imported before writing any ids.
\item Build each prompt string once (Appendix~\ref{sec:s-prompts}), with rows sorted by passage link and question number.
\item Turn the same strings into ids in each environment, with the same tokenizer files.
\item Score all id files with one model environment, one set of weights and one precision.
\item Apply the split, seeds and bootstrap of Appendix~\ref{sec:s-stats}.
\end{enumerate}
A quick first check needs no GPU: compare the ids of a few passages in the target language across the two releases.

\end{document}